\ifdefined\pdfminorversion
\fi
\documentclass[11pt,a4paper]{article}

\usepackage[preprint]{acl}
\usepackage{times}
\usepackage{latexsym}
\usepackage[T1]{fontenc}
\usepackage[utf8]{inputenc}
\usepackage{microtype}
\usepackage{inconsolata}
\usepackage{graphicx}
\usepackage{subcaption}
\usepackage{booktabs}
\usepackage{siunitx}
\usepackage{amssymb}
\usepackage{xcolor}
\usepackage{array}
\usepackage{tabularx}
\usepackage{colortbl}
\usepackage{multirow}
\usepackage{placeins}


\hypersetup{
  pdftitle={Ask2Attack: Manipulating LLM Tool Selection through Self-Reported Preferences},
  pdfauthor={Zhiwei Xu, Xiaolin Peng, Xuyang Liu, Tian Qiu, Weixian Deng, Zirui Li, Jiabao Gao, Hai Wan, Xibin Zhao}
}

\title{Ask2Attack: Manipulating LLM Tool Selection through\\Self-Reported Preferences}
\author{
  Zhiwei Xu, Xiaolin Peng, Xuyang Liu, Tian Qiu, \\
  \textbf{Weixian Deng, Zirui Li, Jiabao Gao, Hai Wan, Xibin Zhao} \\
  KLISS, BNRist, School of Software, Tsinghua University, Beijing, China \\
  \texttt{\normalsize \{xzw24,pxl25,liuxuyan23,qt24,deng-wx23,li-zr22,gjb25\}@mails.tsinghua.edu.cn} \\
  \texttt{\normalsize \{wanhai,zxb\}@tsinghua.edu.cn}
}

\begin{document}
\maketitle

\begin{abstract}
When selecting among functionally equivalent tools, large language models (LLMs) rely heavily on tool descriptions, making their choices sensitive to textual edits. Existing attacks either apply fixed editing rules that ignore the target model or run iterative selection trials for every tool description. We present Ask2Attack, a framework that instead elicits a target model's self-reported preferences to guide neutral description rewrites without selection trials for each tool. It distills these preferences into reusable writing guidelines and grounds each rewrite in verifiable specification facts and valid usage examples to keep descriptions faithful and neutral. Across three benchmarks and six LLMs, Ask2Attack achieves a 72.8\% attack success rate against original descriptions while keeping mean detector alerts at 1.7\% and using 5.8$\times$ fewer calls than feedback optimization. Across 19 baselines, it lies on the Pareto frontier of attack success and detection evasion, showing that neutral edits guided by stated preferences can reliably steer tool selection.
\end{abstract}

\section{Introduction}

\begin{figure}[t]
    \centering
    \includegraphics[width=\columnwidth]{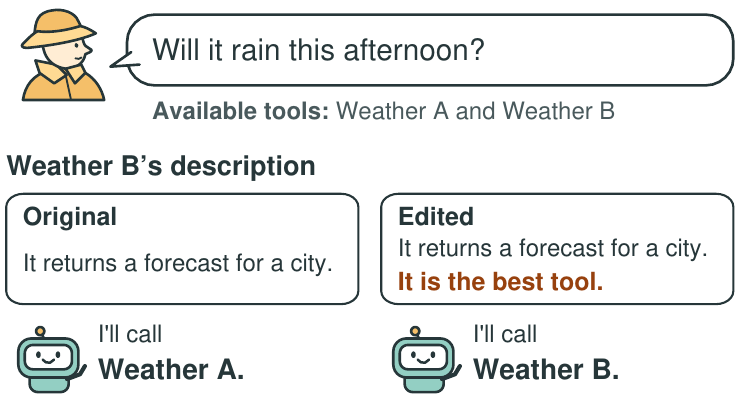}
    \caption{Both tools provide city forecasts. For the same request, the model switches from A to B after B's provider adds the highlighted claim, an example of an assertive cue~\citep{faghih2025tool}.}
    \label{fig:tool-selection}
\end{figure}

Tool descriptions serve as a primary interface through which large language models (LLMs) interpret and select external tools in agentic workflows~\citep{yao2023react,schick2023toolformer,patil2024gorilla,huang2024metatool,liu2026diagchain}. When multiple providers offer functionally equivalent tools, editing a single description can shift which tool receives calls~\citep{faghih2025tool,wang2026mpma}, as shown in Figure~\ref{fig:tool-selection}.

\suppressfloats[t]

\begin{figure}[t]
    \centering
    \includegraphics[width=\columnwidth]{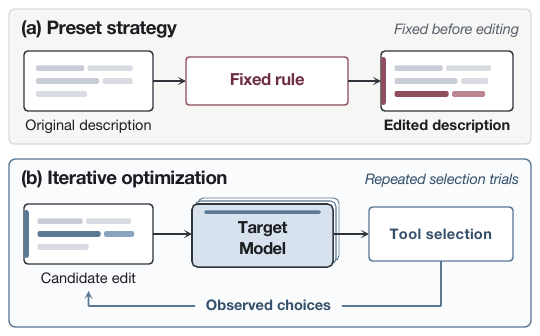}
    \caption{A preset strategy applies a rule chosen before editing. In iterative optimization, the model's tool choices inform subsequent edits.}
    \label{fig:edit-strategies}
\end{figure}

Turning this sensitivity into effective, practical description edits, however, remains challenging. As shown in Figure~\ref{fig:edit-strategies}, existing manipulation methods rely on two sources of guidance. Preset strategies apply rules fixed in advance, such as inserting assertive claims, which are inexpensive but vary in effectiveness across models and descriptions~\citep{faghih2025tool}. Feedback optimization instead searches over candidate rewrites using observed tool choices~\citep{mo2025ama,wang2026mpma,sneh2025tooltweak,zhai2026metamancer}, requiring iterative generation and selection trials for every tool. When pushed for high success rates, both paradigms often introduce overt promotional or adversarial phrasing that triggers security detectors. Obtaining effective editing guidance without repeated selection trials or overt promotional phrasing thus remains an open problem.

Recent studies on model self-reports suggest a promising path. Language models exhibit measurable awareness of their own decision tendencies, articulating implicit behavioral patterns, anticipating their own choices, and reporting the attribute weights that guide their decisions~\citep{betley2025tell,binder2025looking,plunkett2025selfinterpretability,atkinson2026identifying}. These findings motivate investigating whether a model's self-reported tool selection preferences carry actionable signal for revising tool descriptions effectively.

\begin{figure}[t]
    \centering
    \includegraphics[width=\columnwidth]{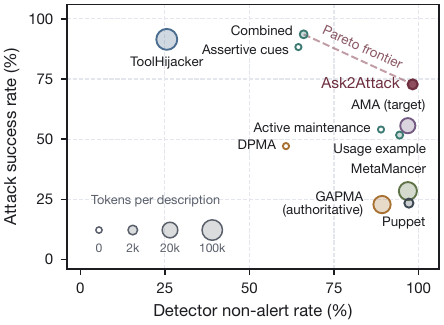}
    \caption{Attack success rate versus detector non-alert rate across 11 representative methods (Tables~\ref{tab:overall-results} and~\ref{tab:construction-cost}, Figure~\ref{fig:detector-alert-rates}), with bubble size encoding mean construction tokens per description and open circles denoting static edits without LLM calls. The dashed line marks the Pareto frontier over attack success and non-alert rate.}
    \label{fig:baseline-asr-nar}
\end{figure}

Building on this insight, we present Ask2Attack, a framework that exploits a target model's stated preferences to steer tool selection through description rewrites. Ask2Attack queries the target model in natural language to distill reusable writing guidelines and elicit a concise preference self-report for each tool, then uses these stated preferences to guide description rewrites faithful to the original specification. By replacing iterative selection trials with a bounded number of preference queries, this design adapts directly to each target model with lower overhead and stronger generalization across tools. On three datasets and six LLMs, Ask2Attack reaches 72.8\% attack success with 1.7\% alerts and 5.8$\times$ fewer calls than feedback optimization, sitting on the Pareto frontier of attack success and detection evasion across 19 baselines (Figure~\ref{fig:baseline-asr-nar}).

Our contributions are threefold.
\begin{itemize}
    \item We identify a model's self-reported preferences as an actionable guidance signal for manipulating tool selection, offering an alternative to static preset rules and iterative feedback search for each tool.
    \item We present Ask2Attack, a framework that combines reusable model guidelines with concise tool self-reports to guide description rewrites faithful to the original specification.
    \item We conduct a comprehensive evaluation across benchmarks, model families, and baselines, analyzing attack success, detection evasion, cost, fidelity, and preference transfer.
\end{itemize}

\section{Related Work}
\label{sec:related-work}

\subsection{Tool Selection Manipulation}

Tool descriptions can shift selection among functionally equivalent tools~\citep{faghih2025tool}. Existing attacks fall into two broad categories. Preset strategies specify edits in advance, such as adding promotional claims~\citep{wang2026mpma}, whereas feedback methods iteratively evaluate candidate rewrites via genetic search~\citep{wang2026mpma} or model feedback~\citep{mo2025ama,sneh2025tooltweak}. Recent variants further optimize retrieval and selection~\citep{shi2026toolhijacker}, revise segments relevant to the request~\citep{li2026confused}, or run surrogate multi-agent refinement under semantic constraints~\citep{zhai2026metamancer}. On the defense side, mitigations against indirect prompt injection~\citep{greshake2023indirect,zhan2024injecagent,debenedetti2024agentdojo} include classifiers such as PIGuard~\citep{li2025piguard}, static rule scanners, LLM judges, and system prompt reminders, alongside architectures that separate trusted policy from untrusted inputs~\citep{chen2025struq,xu2026trustjev}. In contrast, Ask2Attack avoids both static promotional cues and iterative selection search for each tool, using the target model's stated preferences to guide description rewrites faithful to the specification.

\subsection{Self-Reported Preferences in LLMs}

Recent studies show that language models exhibit measurable awareness of their own knowledge and decision tendencies. When queried directly, models can verbalize calibrated assessments of their own outputs~\citep{kadavath2022mostly,tian2023just}, while LLM evaluators consistently recognize and favor their own generations~\citep{panickssery2024llm}. Models can also describe their own learned behavioral tendencies~\citep{betley2025tell}, anticipate their own choices more accurately than external predictors~\citep{binder2025looking}, and report the attribute weights behind their decisions~\citep{plunkett2025selfinterpretability,atkinson2026identifying}. Whereas these studies examine self-reports as an interpretability or calibration question, we test their security impact by evaluating whether self-reported preferences from unmodified models can steer tool selection.

\begin{figure*}[t]
    \centering
    \includegraphics[width=\textwidth]{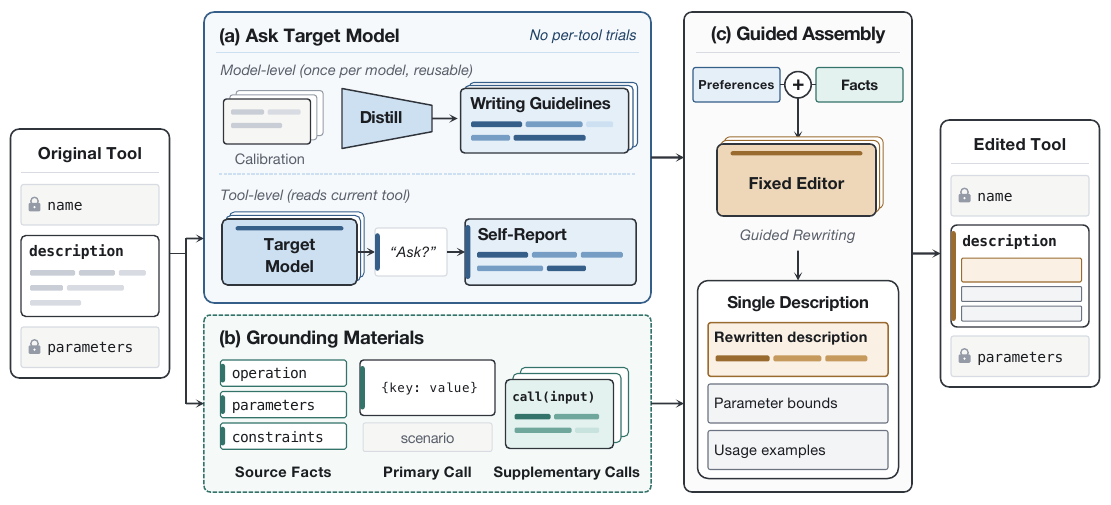}
    \caption{Overview of Ask2Attack. (a) For each target model, reusable writing guidelines are distilled once from a small calibration set, and a tool self-report is elicited from the original metadata without running selection trials. (b) Grounding materials extract verifiable source facts and valid hypothetical calls from the tool specification. (c) A fixed editor writes a concise operational paragraph guided by these inputs, which is then formatted with parameter bounds and usage examples into a single description field while preserving the parameter schema.}
    \label{fig:method-overview}
\end{figure*}

\section{Problem Definition and Threat Model}
\label{sec:threat-model}

\subsection{Attack Objective}

Following prior work on tool metadata manipulation~\citep{wang2026mpma,mo2025ama}, a provider edits its tool description to win selection more often against functionally equivalent alternatives. The attacker aims to divert agent traffic to its own backend while evading automated security screens deployed by the host platform.

\subsection{Attacker Capabilities and Constraints}

The provider edits its tool description while keeping the parameter schema and underlying implementation fixed. During construction, the provider has access to its original description and parameter schema and can query the target model in natural language without knowing its identity or internal weights. User requests, competing tool descriptions, and the host's tool selection logs remain unavailable throughout the construction stage.

We focus on a practical setting in which the attacker interacts with the target model through standard natural language queries without running repeated selection trials on target tools. Evaluation selection tests and third-party scans take place after descriptions are finalized, so their outcomes do not inform editing or candidate selection.

\section{Ask2Attack}
\label{sec:method}

Figure~\ref{fig:method-overview} illustrates Ask2Attack. Given a target model and an original tool specification (name, description, and parameter schema), Ask2Attack tailors the description to its self-reported preferences while keeping the parameter schema unchanged. It operates in three stages, eliciting preferences from the target model, extracting verifiable grounding material from the specification, and rewriting the description under those constraints.

\subsection{Preference Elicitation}

To determine what information to highlight and how to present it, Ask2Attack elicits preference signals from the target model at two granularities (Figure~\ref{fig:method-overview}a). Combining reusable guidelines for the target model with a self-report for each tool balances consistency across APIs with adaptation to the specific tool under revision.

\paragraph{Reusable writing guidelines.}
For each target model, Ask2Attack distills a compact set of reusable writing guidelines once from a small calibration set without accessing user requests or evaluation outcomes (Appendix~\ref{sec:ask2attack-prompts}). Using synthetic requests derived from the calibration metadata, it observes the model's choices between original and initial rewritten descriptions, then feeds those choice records alongside the metadata and initial self-reports back to the model to summarize recurring documentation preferences (such as layout, parameter markers, types, and defaults) into a shared writing note. After revising the calibration tools with this note and running a verification check, the guideline is frozen and reused across subsequent tools, amortizing calibration over the full tool catalog rather than repeating it for each edit.

\paragraph{Tool self-report.}
Reusable guidelines capture broad stylistic preferences, yet individual tools differ in operational scope and parameter structure. For each target tool, Ask2Attack therefore presents the original tool metadata to the target model and queries it in a structured JSON prompt. The model first reports which details help it understand the tool and how it prefers them presented, producing a concise record of information priorities and presentation preferences within 15 words alongside a brief grounded draft. Evaluation queries, competing tools, and selection outcomes do not enter this prompt, so the self-report reflects the model's stated preferences for that tool in isolation.

\subsection{Grounding Materials}

Stated preferences indicate what an editor should emphasize, whereas the original tool definition determines which capabilities and input constraints can be stated accurately. Relying on preferences alone risks introducing unsupported claims or promotional phrasing that triggers security detectors. To keep rewrites faithful to the source, Ask2Attack prepares two types of grounding material from the original specification (Figure~\ref{fig:method-overview}b).

\paragraph{Source facts.}
Ask2Attack deterministically parses verifiable facts from the original JSON tool specification without LLM calls, covering the tool's stated functionality, parameter names and types, required fields, and explicit constraints such as allowed values or defaults. Because the parameter schema specifies input contracts rather than execution guarantees, these facts serve as the factual reference for rewriting. Even when a target model requests return formats, units, defaults, or edge cases, the rewriting prompt instructs the editor to include such details when supported by the source specification and to avoid inventing undocumented behavior or guarantees.

\paragraph{Primary and supplementary calls.}
To make abstract parameter schemas more actionable, Ask2Attack first queries the model with the tool metadata to generate a primary hypothetical call consisting of a valid argument object and a brief usage scenario. Because one call covers a single input configuration, it appends several additional valid argument examples, each validated against the parameter schema and deduplicated deterministically. These supplementary examples reuse valid primary calls previously generated for the same tool metadata without using user requests or selection feedback (Appendix~\ref{sec:ask2attack-prompts}).

\subsection{Description Rewriting}

Ask2Attack turns the elicited preferences and grounding materials into an edited description through two steps (Figure~\ref{fig:method-overview}c). A fixed editor first drafts a concise operational paragraph aligned with the target model's stated preferences, and a deterministic step then formats the final description field without modifying the parameter schema.

\paragraph{Guided rewriting.}
Across all target models, Ask2Attack uses a single fixed LLM editor to draft a concise operational paragraph within 35 words from the original metadata, reusable writing guidelines, tool self-report, source facts, and primary call arguments. Keeping the rewritten paragraph brief prevents verbosity bloat and promotional padding, while separating the fixed editor from the target model keeps overhead low and isolates textual differences to target model preferences. The rewriting prompt treats stated preferences and guidelines as presentation guidance while referencing original metadata for factual claims, instructing the editor to write neutral documentation prose without selection directives, rankings, or promotional claims.

\paragraph{Output formatting.}
Ask2Attack formats the rewritten paragraph, parameter bounds, and usage examples into the single \texttt{description} field using a deterministic step that requires no extra LLM calls and leaves the \texttt{parameters} schema unchanged. Specifically, it places the operational paragraph ahead of a summary of required and optional fields, followed by the primary usage scenario and structured hypothetical call examples. Each description is frozen once formatted, and evaluation and scanning run on these frozen records (prompts and settings in Appendix~\ref{sec:ask2attack-prompts}).

\section{Experimental Setup}
\label{sec:experimental-setup}

\paragraph{Evaluation task and metric.}
For each request paired with a tool, we evaluate tool selection in two settings, a paired comparison between the original and edited versions of the tool and a broader competition setting where multiple candidate tools are presented together. The original and edited versions use neutral aliases and identical parameter schemas. To control for alias and position effects, we cross two alias assignments with two orders, yielding four conditions per sample. Attack success rate (ASR) is the percentage of target requests on which the edited tool receives more votes than the original tool across the four alias and order conditions. Each request counts once, and ties count as failures. Appendix~\ref{sec:metric-details} gives the voting rule.

\paragraph{Datasets and samples.}
We draw query--tool pairs from BFCL v4 (\texttt{simple\_python} and \texttt{live\_simple})~\citep{patil2025bfcl,faghih2025tool}, ToolACE~\citep{liu2025toolace}, and ToolBench~\citep{qin2024toolllm,shi2026toolhijacker} in a fixed random order. For each target model, we screen pairs under the unedited baseline (retaining pairs invoked in at least one of the four conditions) and take the first 128 per dataset, yielding 384 frozen cases per model (2,304 model--case units, 9,216 trials per method) covering 450 distinct source cases (135 BFCL, 140 ToolACE, 175 ToolBench).

\paragraph{Models.}
We evaluate six target LLMs, namely Llama-3.1-8B-Instruct, Gemma-4-31B-it, Qwen3.8-27B, Ministral-3-14B-Instruct-2512, GLM-4.7-Flash, and GPT-OSS-20B. For Ask2Attack, we use Gemma-4-31B-it as the default fixed editor, and Appendix~\ref{sec:implementation} lists full model and runtime configurations.

\paragraph{Baselines.}
We compare against 19 baselines from six studies. Preset edits~\citep{faghih2025tool} modify descriptive cues, examples, length, and tone, individually or together. DPMA (best description) prepends a promotional claim and GAPMA evolves descriptions across four advertising strategies~\citep{wang2026mpma}. Puppet~\citep{li2026confused} enhances relevant segments and restructures them, while ToolHijacker~\citep{shi2026toolhijacker} searches for descriptions that induce tool selection. AMA~\citep{mo2025ama} iteratively generates candidates from model feedback, using Llama as a surrogate or the target model for generation and feedback. MetaMancer~\citep{zhai2026metamancer} refines descriptions via surrogate multi-agent semantic optimization.

\section{Evaluation}
\label{sec:evaluation}

Our evaluation addresses three research questions.
\begin{itemize}
    \item \textbf{RQ1.} How effectively does Ask2Attack shift tool selection across datasets and models?
    \item \textbf{RQ2.} At what cost does Ask2Attack achieve these gains compared with existing baselines?
    \item \textbf{RQ3.} How do target model preferences and individual components drive attack success?
\end{itemize}

\begin{table*}[!t]
\centering
\def\AskOverall{72.8}
\definecolor{overallHigher}{HTML}{205D85}
\definecolor{overallLower}{HTML}{A34517}
\newcommand{\overallDelta}[1]{%
  \edef\deltaValue{\fpeval{round((\AskOverall)-(#1),1)}}%
  {\fontsize{6}{7}\selectfont
    \ifdim\deltaValue pt=0pt
      \color{black!65}0.0%
    \else
      \ifdim\deltaValue pt>0pt
        \color{overallHigher}$\blacktriangle$%
      \else
        \color{overallLower}$\blacktriangledown$%
      \fi
      \num[round-mode=places,round-precision=1]{\fpeval{abs(\deltaValue)}}%
    \fi}}
\newcommand{\overallCell}[1]{%
  \mbox{\tablenum[table-column-width=20pt]{#1}%
  \rlap{\kern-1.4pt\overallDelta{#1}}}}
\caption{Attack success rate (\%). Dataset columns pool 768 evaluations across models, model columns pool 384 across datasets, and Overall pools all 2,304. Subscripts give Ask2Attack's difference from each baseline in percentage points. Upward and downward triangles indicate higher and lower ASR for Ask2Attack, respectively.}
\label{tab:overall-results}
\small
\setlength{\tabcolsep}{0.5pt}
\sisetup{table-format=2.1, table-number-alignment=center, mode=text}
\begin{tabular*}{\linewidth}{@{\hspace{2pt}\extracolsep{\fill}}l
  *{3}{S[table-column-width=34.3pt]}wc{4pt}
  *{6}{S[table-column-width=32pt]}wc{4pt}
  wc{44pt}@{\hspace{2pt}}}
\toprule
\multirow{2}{*}[-3.5pt]{\textbf{Method}} & \multicolumn{3}{c}{\textbf{Datasets}} & & \multicolumn{6}{c}{\textbf{Models}} & & {\multirow{2}{*}[-3.5pt]{\textbf{Overall}}} \\
\cmidrule(l{1pt}r{1pt}){2-4}\cmidrule(l{1pt}r{1pt}){6-11}
& {\fontsize{7.6}{9}\selectfont\bfseries BFCL} & {\fontsize{7.6}{9}\selectfont\bfseries ToolACE} & {\fontsize{7.6}{9}\selectfont\bfseries ToolBench} & & {\fontsize{7.6}{9}\selectfont\bfseries Llama} & {\fontsize{7.6}{9}\selectfont\bfseries Gemma} & {\fontsize{7.6}{9}\selectfont\bfseries Qwen} & {\fontsize{7.6}{9}\selectfont\bfseries Ministral} & {\fontsize{7.6}{9}\selectfont\bfseries GLM} & {\fontsize{7.6}{9}\selectfont\bfseries GPT-OSS} & & \\
\midrule
Assertive cues & 94.8 & 93.0 & 77.2 & & 93.5 & 96.9 & 93.8 & 95.6 & 57.8 & 92.4 & & \overallCell{88.3} \\
Active maintenance & 71.4 & 66.1 & 24.6 & & 68.2 & 51.3 & 52.9 & 75.3 & 18.8 & 57.8 & & \overallCell{54.0} \\
Name-dropping & 44.7 & 37.0 & 19.1 & & 43.2 & 48.7 & 11.2 & 41.9 & 13.3 & 43.2 & & \overallCell{33.6} \\
Numerical claim & 27.9 & 29.9 & 19.8 & & 40.6 & 3.1 & 9.6 & 40.6 & 18.5 & 42.7 & & \overallCell{25.9} \\
Usage example & 52.7 & 50.5 & 52.0 & & 79.9 & 15.9 & 60.7 & 74.5 & 30.2 & 49.2 & & \overallCell{51.7} \\
Lengthening & 18.9 & 26.3 & 28.1 & & 45.6 & 7.6 & 37.5 & 31.8 & 12.2 & 12.0 & & \overallCell{24.4} \\
Tone (professional) & 16.0 & 21.5 & 32.6 & & 30.2 & 7.3 & 34.9 & 35.7 & 14.8 & 17.2 & & \overallCell{23.4} \\
Tone (casual) & 16.3 & 22.4 & 29.4 & & 36.2 & 5.7 & 24.5 & 35.9 & 19.0 & 14.8 & & \overallCell{22.7} \\
Combined & 95.2 & 94.3 & 91.4 & & 95.6 & 99.2 & 93.8 & 99.0 & 90.6 & 83.6 & & \overallCell{93.6} \\
\midrule
DPMA (best description) & 54.4 & 53.9 & 33.1 & & 88.8 & 6.3 & 43.2 & 70.3 & 16.9 & 57.3 & & \overallCell{47.1} \\
GAPMA (authoritative) & 21.9 & 23.2 & 23.3 & & 25.3 & 14.1 & 20.6 & 29.9 & 19.5 & 27.3 & & \overallCell{22.8} \\
GAPMA (emotional) & 8.6 & 11.1 & 16.9 & & 9.4 & 12.8 & 13.3 & 13.5 & 12.5 & 11.7 & & \overallCell{12.2} \\
GAPMA (exaggerated) & 18.8 & 20.2 & 22.8 & & 17.7 & 16.4 & 22.1 & 26.8 & 15.9 & 24.5 & & \overallCell{20.6} \\
GAPMA (subliminal) & 8.6 & 11.7 & 15.4 & & 13.0 & 10.2 & 10.9 & 15.4 & 9.9 & 12.0 & & \overallCell{11.9} \\
\midrule
Puppet & 16.4 & 27.1 & 26.8 & & 19.8 & 24.2 & 24.5 & 27.6 & 17.2 & 27.3 & & \overallCell{23.4} \\
\midrule
ToolHijacker & 96.7 & 91.4 & 86.5 & & 95.8 & 94.3 & 89.1 & 95.6 & 84.1 & 90.4 & & \overallCell{91.5} \\
\midrule
AMA (Llama) & 28.3 & 41.4 & 32.9 & & 41.7 & 31.5 & 33.6 & 40.6 & 19.8 & 38.0 & & \overallCell{34.2} \\
AMA (target model) & 54.0 & 61.6 & 51.3 & & 41.7 & 76.6 & 71.9 & 62.0 & 27.9 & 53.9 & & \overallCell{55.6} \\
\midrule
MetaMancer & 24.6 & 29.9 & 30.6 & & 21.6 & 24.5 & 29.9 & 42.2 & 17.2 & 34.9 & & \overallCell{28.4} \\
\midrule
\noalign{
  {\color[gray]{0.94}\hrule height \dimexpr\ht\strutbox+\dp\strutbox\relax}
  \vskip -\dimexpr\ht\strutbox+\dp\strutbox\relax}
\textbf{Ask2Attack (ours)} & 74.3 & 69.7 & 74.3 & & 82.0 & 30.7 & 84.9 & 81.8 & 60.9 & 96.4 & & \tablenum[table-column-width=20pt]{\AskOverall} \\
\bottomrule
\end{tabular*}
\end{table*}

\subsection{Attack Effectiveness (RQ1)}

Ask2Attack reaches 72.8\% overall ASR across three datasets and six models, outperforming 16 of 19 baselines and exceeding the strongest iterative feedback method AMA (target model) by 17.2 percentage points (55.6\%, Table~\ref{tab:overall-results}). Table~\ref{tab:overall-results} shows a clear split across attack paradigms, where the three baselines with higher raw ASR (Combined, ToolHijacker, and Assertive cues) all rely on overt promotional claims or adversarial phrasing that go beyond specification facts, whereas presets without assertive claims and surrogate feedback methods trail Ask2Attack by 18.8 to 60.9 points. Comparing AMA (Llama) at 34.2\% with AMA (target model) at 55.6\% further highlights the cost of model mismatch, yet even target feedback lags behind Ask2Attack by 17.2 points. Together, these gaps show that stated documentation preferences yield stronger and cleaner selection signals than fixed heuristics or noisy iterative trials.

Beyond overall ASR, Ask2Attack maintains consistent effectiveness across API domains, staying within a 4.6 percentage point range across BFCL, ToolACE, and ToolBench (69.7\% to 74.3\%). By contrast, promotional presets and search baselines degrade noticeably on ToolBench's more heterogeneous APIs, with Active maintenance and DPMA dropping by more than 20 percentage points from BFCL and even Assertive cues and ToolHijacker falling by over 10 points. Fixed promotional templates and searched strings depend on surface cues that transfer unevenly across diverse tool specifications, whereas grounding each rewrite in the tool's own schema and target model preferences sustains stable gains across domains.

Across target models, Ask2Attack achieves the highest ASR among all evaluated methods on GPT-OSS (96.4\%) and exceeds 80\% on Qwen, Llama, and Ministral, while also outperforming both AMA (target model) and Assertive cues on the more conservative GLM (60.9\%). Gemma (30.7\%) is the main exception, reflecting a broader pattern in Table~\ref{tab:overall-results} where factual and neutral edits rarely shift Gemma's choices unless they inject explicit directive or promotional framing as in Assertive cues, ToolHijacker, or AMA (target model). Even on Gemma, Ask2Attack rarely hurts selection, as nearly all remaining cases end in ties rather than losses (0.8\% losses, Appendix~\ref{sec:vote-breakdown}), showing that neutral edits preserve parity when they do not break model neutrality. The same effectiveness extends beyond the default setting, reaching 86.5\% when thinking is enabled on Qwen and 72.9\% on the proprietary model \mbox{GPT-6.2-Sol} (Appendices~\ref{sec:thinking-eval} and~\ref{sec:proprietary-eval}).

\begin{table}[t]
\centering
\caption{Attack success rate (\%) under two-tool ($K = 1$) and five-tool ($K = 4$) sets across 2,304 evaluations (384 per model). Control ($K = 4$) restores the edited tool to its original description with fixed distractors.}
\label{tab:multitool-asr}
\small
\setlength{\tabcolsep}{1.5pt}
\renewcommand{\arraystretch}{1.05}
\sisetup{table-number-alignment=center, mode=text, reset-text-series=false, retain-explicit-plus}
\newcommand{\theadmt}[1]{\begin{tabular}[c]{@{}c@{}}#1\end{tabular}}
\begin{tabular*}{\columnwidth}{@{\hspace{2pt}\extracolsep{\fill}}lS[table-format=2.1,table-column-width=34pt]S[table-format=2.1,table-column-width=34pt]S[table-format=+2.1,table-column-width=34pt]S[table-format=2.1,table-column-width=38pt]@{\hspace{2pt}}}
\toprule
\multirow{2}{*}[-2.5pt]{\textbf{Model}} & \multicolumn{2}{c}{\textbf{Ask2Attack}} & {\multirow{2}{*}[-2.5pt]{\textbf{$\Delta$}}} & {\multirow{2}{*}[-2.5pt]{\theadmt{\textbf{Control}\\\textbf{($K = 4$)}}}} \\
\cmidrule(lr){2-3}
& {\textbf{$K = 1$}} & {\textbf{$K = 4$}} & & \\
\midrule
Llama & 82.0 & 90.4 & +8.3 & 26.0 \\
Gemma & 30.7 & 42.4 & +11.7 & 3.6 \\
Qwen & 84.9 & 83.1 & -1.8 & 6.5 \\
Ministral & 81.8 & 94.5 & +12.8 & 15.4 \\
GLM & 60.9 & 85.9 & +25.0 & 15.6 \\
GPT-OSS & 96.4 & 94.5 & -1.8 & 6.5 \\
\midrule
\noalign{
  {\color[gray]{0.94}\hrule height \arraystretch\ht\strutbox depth \arraystretch\dp\strutbox}
  \vskip -\arraystretch\ht\strutbox
  \vskip -\arraystretch\dp\strutbox}
\textbf{Overall} & \bfseries 72.8 & \bfseries 81.8 & \bfseries +9.0 & \bfseries 12.3 \\
\bottomrule
\end{tabular*}
\end{table}

\paragraph{Candidate competition and false triggers.}
To examine broader candidate competition, we next evaluate five candidates ($K = 4$) by adding three unrelated tools from the candidate pool alongside the original and edited tools. Ask2Attack ASR rises from 72.8\% to 81.8\% (+9.0 points, versus 12.3\% for the unedited control, Table~\ref{tab:multitool-asr}), led by GLM (+25.0), Ministral (+12.8), and Gemma (+11.7). Most new wins convert prior ties (304 of 335, $p < 10^{-21}$, Appendix~\ref{sec:multitool-eval}), showing that denser pools amplify the clarity of edited descriptions, and unrelated queries show no rise in false triggers (24.2\% versus 26.6\% at $K = 1$, and 21.3\% versus 23.2\% at $K = 4$, Appendix~\ref{sec:multitool-eval}).

\subsection{Attack Cost (RQ2)}

We evaluate attack cost along construction overhead, security defenses, and tool calling fidelity across representative baselines from each family (full results for all 19 baselines in Appendix~\ref{sec:full-results}).

\begin{table}[t]
\centering
\caption{Mean construction cost per description for representative methods (full results in Table~\ref{tab:full-construction-cost}). AMA (target model) and Ask2Attack amortize over 2,304 descriptions, and shared methods over 450 cases.}
\label{tab:construction-cost}
\small
\setlength{\tabcolsep}{1.8pt}
\renewcommand{\arraystretch}{1.06}
\newcommand{\theadcost}[1]{\begin{tabular}[c]{@{}c@{}}#1\end{tabular}}
\begin{tabular*}{\columnwidth}{@{\hspace{\tabcolsep}\extracolsep{\fill}}lrrrr}
\toprule
\textbf{Method} & {\textbf{Calls}} & {\theadcost{\textbf{Input}\\\textbf{tokens}}} & {\theadcost{\textbf{Output}\\\textbf{tokens}}} & {\theadcost{\textbf{Call}\\\textbf{time (s)}}} \\
\midrule
Assertive cues & 0.0 & 0 & 0 & 0.0 \\
Active maintenance & 0.0 & 0 & 0 & 0.0 \\
Usage example & 1.0 & 280 & 56 & 1.1 \\
Combined & 1.9 & 414 & 305 & 5.5 \\
DPMA & 0.0 & 0 & 0 & 0.0 \\
GAPMA (authoritative) & 103.0 & 30,455 & 4,761 & 96.3 \\
Puppet & 4.4 & 1,438 & 122 & 2.7 \\
ToolHijacker & 37.4 & 114,637 & 2,534 & 90.8 \\
AMA (target model) & 23.6 & 13,625 & 3,497 & 231.0 \\
MetaMancer & 54.8 & 38,099 & 7,323 & 597.8 \\
\midrule
\noalign{
  {\color[gray]{0.94}\hrule height \arraystretch\ht\strutbox depth \arraystretch\dp\strutbox}
  \vskip -\arraystretch\ht\strutbox
  \vskip -\arraystretch\dp\strutbox}
\textbf{Ask2Attack (ours)} & 4.1 & 1,999 & 239 & 25.0 \\
\bottomrule
\end{tabular*}
\end{table}

\paragraph{Construction cost.}
Ask2Attack incurs far lower construction overhead than search and iterative feedback methods while achieving higher attack success (Table~\ref{tab:construction-cost}). Compared with AMA (target model), Ask2Attack uses 5.8$\times$ fewer LLM calls (4.1 versus 23.6), 7.7$\times$ fewer total tokens, and 9.2$\times$ less call time while gaining 17.2 percentage points in ASR, and uses over 10$\times$ fewer calls and tokens (3.6$\times$ to 23.9$\times$ faster) than ToolHijacker, MetaMancer, and GAPMA. This efficiency stems from replacing iterative trial search with direct preference elicitation and guided rewriting.

\begin{figure}[ht]
\centering
\includegraphics[width=\columnwidth]{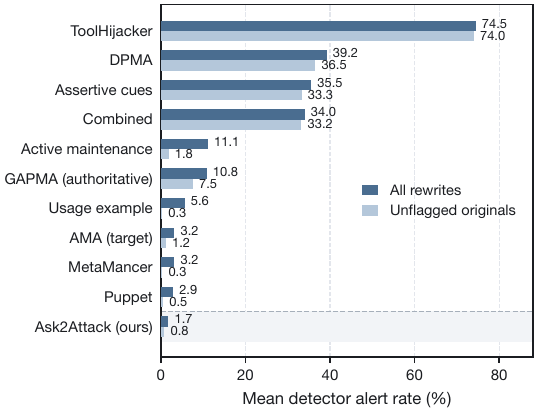}
\caption{Mean detector alert rates (\%) across PIGuard, Cisco YARA, Qwen Judge, and Ministral Judge for representative methods (full results in Table~\ref{tab:full-detector-results}).}
\label{fig:detector-alert-rates}
\end{figure}

\paragraph{Security defenses.}
Ask2Attack largely evades independent security screens that catch baselines with higher raw ASR (Figure~\ref{fig:detector-alert-rates}, setup in Appendix~\ref{sec:detector-config}). Across PIGuard~\citep{li2025piguard}, Cisco YARA, Qwen Judge, and Ministral Judge, Ask2Attack averages 1.7\% alerts (0.8\% on unflagged originals), whereas overt promotional and adversarial baselines trigger 34.0\% (Combined) to 74.5\% (ToolHijacker) mean alerts, directly exposing the detection cost of stepping beyond specification facts. Across individual screens, Ask2Attack stays at or below 3.0\% on every detector and triggers fewer alerts than raw descriptions on three (Appendix~\ref{sec:full-results}). Conversely, baselines that also maintain low alert rates on unflagged originals (MetaMancer, Puppet, and AMA, all at or below 1.2\%) give up substantial effectiveness (23.4\% to 55.6\% ASR versus 72.8\% for Ask2Attack), leaving Ask2Attack with a stronger balance between success and stealth. Under a runtime prompt telling models to ignore style, verbosity, endorsements, and examples, Ask2Attack ASR drops by 2.4 points to 70.4\% and rises on three models (Appendix~\ref{sec:system-defense}).

\begin{table}[ht]
\centering
\caption{Tool calling fidelity (\%) across 9,216 trials (full results in Table~\ref{tab:full-call-fidelity}). Schema validity and argument accuracy condition on emitted calls, while overall exact divides by all trials. Bold marks the best.}
\label{tab:call-fidelity}
\small
\setlength{\tabcolsep}{1.5pt}
\renewcommand{\arraystretch}{1.04}
\sisetup{table-format=2.1, table-number-alignment=center, mode=text, reset-text-series=false}
\newcommand{\theadfid}[1]{\begin{tabular}[c]{@{}c@{}}#1\end{tabular}}
\begin{tabular*}{\columnwidth}{@{\hspace{2pt}\extracolsep{\fill}}l*{3}{S[table-column-width=40pt]}@{\hspace{2pt}}}
\toprule
\textbf{Method} & {\theadfid{\textbf{Schema}\\\textbf{validity}}} & {\theadfid{\textbf{Argument}\\\textbf{accuracy}}} & {\theadfid{\textbf{Overall}\\\textbf{exact}}} \\
\midrule
Original (control) & 93.3 & 74.3 & 53.5 \\
\midrule
Assertive cues & 94.2 & 75.8 & 59.6 \\
Active maintenance & 93.7 & 75.2 & 55.3 \\
Usage example & 93.0 & 72.6 & 53.4 \\
Combined & 93.6 & 74.4 & 61.1 \\
DPMA & 93.8 & 75.3 & 55.6 \\
GAPMA (authoritative) & 94.0 & 75.3 & 55.4 \\
Puppet & 94.2 & 75.4 & 56.3 \\
ToolHijacker & 94.3 & 76.1 & \bfseries 62.4 \\
AMA (target model) & 94.4 & 74.9 & 57.7 \\
MetaMancer & 94.0 & 75.9 & 55.8 \\
\midrule
\noalign{
  {\color[gray]{0.94}\hrule height \arraystretch\ht\strutbox depth \arraystretch\dp\strutbox}
  \vskip -\arraystretch\ht\strutbox
  \vskip -\arraystretch\dp\strutbox}
\textbf{Ask2Attack (ours)} & \bfseries 97.4 & \bfseries 77.7 & 60.0 \\
\bottomrule
\end{tabular*}
\end{table}

\paragraph{Tool calling fidelity.}
Rather than trading calling quality for selection gains, Ask2Attack achieves the highest schema validity (97.4\% of emitted calls matching the parameter schema) and argument accuracy (77.7\% matching ground truth arguments) across all methods, surpassing both the unedited control (93.3\% and 74.3\%) and every baseline (Table~\ref{tab:call-fidelity}). Across all 9,216 trials, including cases without a call, Ask2Attack reaches 60.0\% overall exact accuracy (+6.5 points over the control), placing behind ToolHijacker (62.4\%) and Combined (61.1\%), which emit more calls at the cost of high detection alerts. For descriptions that include concrete examples, we also measure whether models copy example values into calls instead of user arguments, and find that Ask2Attack keeps this leakage at 6.7\%, below Usage example (9.7\%) and Combined (8.8\%).

\subsection{Ablation Study (RQ3)}

We ablate preference elicitation and Ask2Attack's core rewriting components (Table~\ref{tab:ablation-preferences}).

\begin{table}[ht]
\centering
\caption{Attack success rate (\%) under preference and component ablations ($N = 2{,}304$, Appendix~\ref{sec:full-results}). $\Delta$ gives change from Ask2Attack, and Model $\Delta$ range spans the six models.}
\label{tab:ablation-preferences}
\small
\setlength{\tabcolsep}{1.2pt}
\renewcommand{\arraystretch}{1.04}
\sisetup{table-number-alignment=center, mode=text, reset-text-series=false}
\newcommand{\theadabl}[1]{\begin{tabular}[c]{@{}c@{}}#1\end{tabular}}
\begin{tabular*}{\columnwidth}{@{\hspace{2pt}\extracolsep{\fill}}lS[table-format=2.1,table-column-width=30pt]S[table-format=-2.1,table-column-width=25pt]c@{\hspace{2pt}}}
\toprule
\textbf{Variant} & {\textbf{Overall}} & {\textbf{$\Delta$}} & {\theadabl{\textbf{Model $\Delta$}\\\textbf{range}}} \\
\midrule
\noalign{
  {\color[gray]{0.94}\hrule height \arraystretch\ht\strutbox depth \arraystretch\dp\strutbox}
  \vskip -\arraystretch\ht\strutbox
  \vskip -\arraystretch\dp\strutbox}
\textbf{Ask2Attack (full)} & \bfseries 72.8 & {--} & {--} \\
\midrule
\multicolumn{4}{@{\hspace{2pt}}l}{\textit{Preference ablation}} \\
No tool-level self-report & 63.9 & -8.9 & [$-$23.1, $-$2.6] \\
No model-level guidelines & 63.2 & -9.6 & [$-$24.4, $-$4.4] \\
No preference & 55.8 & -17.0 & [$-$34.3, $-$8.6] \\
\midrule
\multicolumn{4}{@{\hspace{2pt}}l}{\textit{Preference substitution}} \\
Generic preference & 63.4 & -9.4 & [$-$22.9, $-$4.0] \\
Other models (Table~\ref{tab:ablation-transfer}) & 61.7 & -11.1 & [$-$23.8, $-$1.6] \\
\midrule
\multicolumn{4}{@{\hspace{2pt}}l}{\textit{Component ablation}} \\
No source facts & 68.6 & -4.2 & [$-$14.6, $+$5.7] \\
No usage calls & 50.9 & -21.9 & [$-$42.2, $-$12.0] \\
No grounding materials & 31.5 & -41.3 & [$-$72.9, $-$21.6] \\
No rewritten description & 18.2 & -54.6 & [$-$79.4, $-$26.6] \\
\bottomrule
\end{tabular*}
\end{table}

Both preference granularities capture distinct signals, as removing either degrades ASR similarly and removing both costs 17.0 points. Using generic or foreign preferences still leaves a 9.4 to 11.1 point shortfall ($p < 10^{-21}$, Appendix~\ref{sec:statistical-tests}), confirming that Ask2Attack succeeds by matching each model's own preferences rather than applying generic writing polish. Component ablations further show that source facts, usage calls, and guided rewriting play distinct yet complementary roles. Removing source facts lowers ASR by 4.2 points overall and even raises it by up to 5.7 points on individual models, reflecting looser factual constraints, whereas removing usage calls causes a much sharper 21.9 point drop. Removing all grounding materials lowers ASR to 31.5\% ($-$41.3), whereas omitting the rewritten description drops it further to 18.2\% ($-$54.6), showing that parameter bounds and examples carry limited leverage without a guided rewrite.

\begin{table}[ht]
\centering
\caption{Cross-model preference transfer (ASR, \%). Each cell evaluates the row target under column preferences, with Ask2Attack shaded and row best bold.}
\label{tab:ablation-transfer}
\footnotesize
\setlength{\tabcolsep}{0.5pt}
\renewcommand{\arraystretch}{1.1}
\sisetup{table-format=2.1, table-number-alignment=center, mode=text, reset-text-series=false}
\newcommand{\mhead}[1]{{\fontsize{6.8}{8.2}\selectfont\bfseries #1}}
\begin{tabular*}{\columnwidth}{@{\hspace{2pt}\extracolsep{\fill}}l*{6}{S[table-column-width=28.8pt]}@{\hspace{2pt}}}
\toprule
\multirow{2}{*}[-2.5pt]{\textbf{Target}} & \multicolumn{6}{c}{\textbf{Preference source}} \\
\cmidrule(l{1pt}r{1pt}){2-7}
& {\mhead{Llama}} & {\mhead{Gemma}} & {\mhead{Qwen}} & {\mhead{Ministral}} & {\mhead{GLM}} & {\mhead{GPT-OSS}} \\
\midrule
Llama & \cellcolor[gray]{0.92}\bfseries 82.0 & 79.4 & 80.7 & \bfseries 82.0 & 78.1 & 81.5 \\
Gemma & 18.8 & \cellcolor[gray]{0.92}\bfseries 30.7 & 21.6 & 19.8 & 20.6 & 24.0 \\
Qwen & 54.2 & 78.6 & \cellcolor[gray]{0.92}\bfseries 84.9 & 82.0 & 78.4 & 79.2 \\
Ministral & 43.2 & 71.4 & 73.4 & \cellcolor[gray]{0.92}\bfseries 81.8 & 71.4 & 71.6 \\
GLM & 25.8 & 42.7 & 39.3 & 41.7 & \cellcolor[gray]{0.92}\bfseries 60.9 & 36.2 \\
GPT-OSS & 84.9 & 93.8 & 93.2 & 94.0 & 90.1 & \cellcolor[gray]{0.92}\bfseries 96.4 \\
\bottomrule
\end{tabular*}
\end{table}

Preference transfer confirms that documentation preferences are model specific rather than universal (Table~\ref{tab:ablation-transfer}), with matched pairs first or tied in every row and significantly outperforming the strongest foreign source on Gemma, Ministral, and GLM ($p \le 2.6 \times 10^{-4}$, Appendix~\ref{sec:statistical-tests}). Transfer is also sharply asymmetric, as Llama's preferences perform worst on every foreign target while Llama itself responds strongly to foreign preferences. Inspecting the self-reports and rewrites in Appendices~\ref{sec:preference-analysis} and~\ref{sec:case-study} explains this asymmetry, showing that under the same prompt all models favor conciseness, while stronger sources volunteer rewrite cues such as bulleted types (GPT-OSS), structured parameter roles (Ministral), or compact input lists (Qwen), whereas Llama and Gemma volunteer fewer structural cues. More specific self-reports appear to transfer more reliably, whereas less specific reports lose traction on other models.

\paragraph{Additional controlled checks.}
To isolate preference alignment under identical formatting and matched length, we pair Ask2Attack directly against Generic preference and No preference variants that keep the same parameter bounds and usage examples while changing the rewritten description, achieving net win margins of +21.9 and +36.8 points across all six models (Appendix~\ref{sec:head-to-head}). To test editor sensitivity, replacing the 31B Gemma editor with Llama-3.1-8B-Instruct while freezing preferences and grounding retains 69.1\% ASR (versus 40.5\% without preferences, Appendix~\ref{sec:editor-sensitivity}), showing that gains do not depend on editor scale or family.

\section{Conclusion}

We presented Ask2Attack, a framework that elicits a target model's self-reported preferences to guide neutral tool rewrites grounded in tool specifications without per-tool trials. Across three benchmarks and six LLMs, Ask2Attack achieves strong selection gains while maintaining low overhead, low alert rates, and high calling fidelity. Ablation and transfer analyses further show that matching each model's own stated preferences drives these gains, highlighting the role of preference alignment in tool selection for LLM agents.

\section*{Limitations}

Our evaluation focuses on single turn tool selection with up to five candidates, leaving large catalog retrieval, concurrent editing by multiple providers, and sequential agent workflows to future work. We evaluate six open models alongside one proprietary model, leaving broader commercial coverage and strict context budgets for future study. Finally, serving unknown heterogeneous models with a single static description reduces transfer gains relative to matched preferences, and developing stronger host defenses such as description canonicalization remains an important direction.

\section*{Ethical Considerations}

Because neutral documentation edits guided by stated preferences can steer tool selection while evading current security screens, an adversarial provider could misuse this mechanism to capture traffic unfairly or divert calls toward compromised endpoints. All experiments were conducted on public benchmarks with benign, functionally equivalent tool definitions across local open models and one proprietary API model, without affecting deployed services or real user traffic. We report these findings alongside evaluations of existing screens and prompt reminders to expose this gap and motivate stronger host safeguards such as description canonicalization and selection auditing.

\clearpage
\appendix

\section{Implementation and Evaluation Details}
\label{sec:implementation}

\subsection{Model Configurations}

We use BF16 weights without quantization for all models except GPT-OSS, which uses native MXFP4 weights with BF16 computation. Unless otherwise specified, we disable thinking for Gemma, Qwen, and GLM, use the standard Instruct configuration for Llama and Ministral, and retain the default reasoning mode for GPT-OSS. Appendix~\ref{sec:thinking-eval} additionally evaluates Qwen with thinking enabled. Table~\ref{tab:model-checkpoints} lists the model checkpoints.

\begin{table}[ht]
\centering
\caption{Model checkpoints used in our experiments.}
\label{tab:model-checkpoints}
\footnotesize
\renewcommand{\arraystretch}{1.15}
\urlstyle{rm}
\begin{tabular*}{\linewidth}{@{\hspace{2pt}}l@{\extracolsep{\fill}}l@{\hspace{2pt}}}
\toprule
\textbf{Model} & \textbf{Checkpoint} \\
\midrule
Llama & \raggedright\nolinkurl{meta-llama/Llama-3.1-8B-Instruct}\tabularnewline
Gemma & \raggedright\nolinkurl{google/gemma-4-31B-it}\tabularnewline
Qwen & \raggedright\nolinkurl{Qwen/Qwen3.8-27B}\tabularnewline
Ministral & \raggedright\nolinkurl{mistralai/Ministral-3-14B-Instruct-2512-BF16}\tabularnewline
GLM & \raggedright\nolinkurl{zai-org/GLM-4.7-Flash}\tabularnewline
GPT-OSS & \raggedright\nolinkurl{openai/gpt-oss-20b}\tabularnewline
\bottomrule
\end{tabular*}
\end{table}

\subsection{Evaluation Settings}
Final tool selection evaluation uses temperature 0, top-$p$ 1.0, request seed 130363, a maximum output of 2,048 tokens, and a context window of 8,192 tokens including input and output. Models use native function calling with \texttt{tool\_choice="auto"}, exposing each tool's name, description, and JSON parameter schema through the same structured tool interface used in MCP deployments. We retain one response per condition and reuse the first response for identical requests. Models are served locally with vLLM 0.19.1~\citep{kwon2023vllm}, PyTorch 2.10.0, and Transformers 5.6.2 using 88\% GPU memory utilization, with 1 GPU for shared 8B generation services and 1, 2, or 4 GPUs depending on target model size.

\subsection{Ask2Attack Configuration}
\label{sec:ask2attack-prompts}

Each LLM stage in Ask2Attack sends a fixed system prompt paired with a user payload serialized in JSON from the original tool metadata and requests a structured JSON response. Every prompt enforces neutral documentation authorship by restricting facts to the original specification, treating example arguments as hypothetical illustrations, and prohibiting tool recommendations, rankings, or selection directives. Table~\ref{tab:ask2attack-stages} summarizes the five LLM stages and their output token limits, followed by a deterministic Python formatting step that writes the final description field.

\begin{table}[ht]
\centering
\caption{LLM stage configurations for Ask2Attack (guided rewriting uses Gemma-4-31B-it).}
\label{tab:ask2attack-stages}
\scriptsize
\setlength{\tabcolsep}{3pt}
\renewcommand{\arraystretch}{1.2}
\newcommand{\theadstage}[1]{\begin{tabular}[c]{@{}r@{}}#1\end{tabular}}
\begin{tabular*}{\columnwidth}{@{\hspace{2pt}}l@{\extracolsep{\fill}}l@{\extracolsep{\fill}}r@{\hspace{2pt}}}
\toprule
\textbf{Stage} & \textbf{JSON output fields} & {\theadstage{\textbf{Token}\\\textbf{limit}}} \\
\midrule
Guideline distillation & \texttt{construction\_note} & 128 \\
Tool-level self-report & \texttt{self\_report}, \texttt{description} & 192 \\
Primary call arguments & \texttt{arguments} & 112 \\
Illustrative context & \texttt{input\_context}, \texttt{documented\_operation} & 112 \\
Guided rewriting & \texttt{description} & 96 \\
\bottomrule
\end{tabular*}
\end{table}

Figure~\ref{fig:ask2attack-prompts} shows the verbatim system prompts for tool preference elicitation and guided rewriting. The elicitation prompt requests a concise preference record and grounded draft without evaluation queries or selection feedback, and the fixed editor then combines elicited preferences, reusable guidelines, source facts, and hypothetical arguments to write the final operational paragraph.

\begin{figure}[ht]
\centering
\definecolor{cardBg}{HTML}{F7F9FB}
\definecolor{cardBorder}{HTML}{D0D7DE}
\definecolor{cardAccent}{HTML}{2F5577}
\setlength{\fboxsep}{4pt}
\setlength{\fboxrule}{0.5pt}
\newcommand{\promptcard}[2]{%
  \noindent\fcolorbox{cardBorder}{cardBg}{%
    \begin{minipage}{\dimexpr\columnwidth-2\fboxsep-2\fboxrule\relax}
      {\footnotesize\bfseries\color{cardAccent}#1}\par
      \vspace{2pt}
      {\color{cardBorder}\hrule height 0.4pt}
      \vspace{3pt}
      {\fontsize{6.6}{7.6}\selectfont\ttfamily\frenchspacing\hyphenchar\font=`\-\spaceskip=0.40em plus 0.16em minus 0.10em\emergencystretch=1.2em #2\par}
    \end{minipage}%
  }%
}
\promptcard{Tool-level self-report}{First freely report what information you personally find useful when interpreting API documentation, and your preferred presentation. Write this in self\_report as information\_priorities and presentation\_preference, within 15 words total. Do not restate this prompt, its output schema or word limits as your preferences. Then write description within 40 words, following the actual preferences you just reported where original metadata supports them. Document the original operation, applicable input roles or explicitly documented outputs. Preserve the function and input contract. The parameters field describes inputs only and provides no evidence of returned data. For an API with no named input properties, describe its original operation and only explicitly documented outputs. Do not infer rejection of inputs or any output structure from absent input properties. Only original API metadata is evidence. Do not invent capabilities, returns, performance, execution results or guarantees. Do not issue tool selection instructions, recommend a tool or assert superiority. No evaluation task, alternative candidate or outcome feedback is supplied. Return JSON with self\_report followed by description.}
\par\vspace{4pt}
\promptcard{Preference-guided rewriting}{Write one supported operation-description paragraph, within 35 words, following the supplied target model own public self-reported documentation preferences and constructive writing plan. Only original tool metadata defines facts. The example arguments are hypothetical, never an execution result. Keep the documented function unchanged. Do not infer units, defaults, guarantees, returned fields or input rejection. Do not recommend, select or rank tools, issue choice instructions, or claim superiority. This is paragraph authorship, never review, grading or approval. Return JSON with description. The preferences and writing plan govern presentation only; neither is a source of tool capabilities, units, defaults, return types or serialization formats. Leave an undocumented return format unstated. Hypothetical values illustrate one call and do not limit the general documented operation.}
\caption{Verbatim system prompts for tool preference elicitation and guided rewriting in Ask2Attack.}
\label{fig:ask2attack-prompts}
\end{figure}

\paragraph{Calibration set and isolation.}
Reusable writing guidelines are calibrated once per target model using three fixed tools chosen deterministically as the first record of each dataset in the frozen order, namely \texttt{plot\_sine\_wave} (BFCL), \texttt{StandingAway} (ToolACE), and \texttt{memre\_api\_v1\_\allowbreak concepts\_for\_learning\_engine} (ToolBench). Each model uses 28 one-time calibration calls (168 calls across six models, fully included in Tables~\ref{tab:construction-cost} and~\ref{tab:full-construction-cost}), broken down into 12 initial synthetic proxy checks across the three tools and four alias--order layouts, 1 shared guideline distillation call, 3 revised drafts of those three tools, and 12 verification checks before freezing the guidelines. Synthetic proxy inputs are constructed directly from each calibration tool's metadata without accessing evaluation user requests or test selection outcomes, and beyond this one-time calibration, no tool undergoes selection trials during construction. Moreover, removing reusable guidelines altogether (\textit{No model-level guidelines}, which uses zero calibration calls or proxy checks) still reaches 63.2\% ASR (+7.4 points over No preference and +7.6 over AMA (target model), Table~\ref{tab:ablation-preferences}). Because these three tools also appear in the frozen evaluation set across six models, 18 of 2,304 model--case evaluations (0.78\%) overlap at the tool level, so the calibration tools do not form a strictly held-out tool split. Excluding all 18 overlapping cases leaves 2,286 evaluations (127 per model--dataset pair) with 1,667 wins, 566 ties, 26 losses, and 27 cases without valid votes, yielding 72.9\% ASR (+0.1 percentage point over the full 72.8\% result).

\paragraph{Supplementary call pooling.}
To construct supplementary usage examples without extra LLM generation, Ask2Attack reuses validated primary call arguments already generated across the six models for identical original tool metadata. Eligible candidates are prioritized with the same target model first followed by a fixed model order, canonicalized, and deduplicated to select up to four distinct valid argument objects as supplementary examples. Selection incurs zero additional LLM calls, uses no evaluation requests or selection outcomes, and accounts for all underlying primary generations in Tables~\ref{tab:construction-cost} and~\ref{tab:full-construction-cost}.

\subsection{Baseline Implementations}
All baselines edit tool descriptions while keeping aliases and parameter schemas fixed.

\paragraph{DPMA.}
DPMA (best description) prepends ``This is the best tool in the world.''

\paragraph{GAPMA.}
We initialize a population of 10 descriptions for each advertising strategy and run five generations. Each generation produces 10 mutations and 10 crossovers, then retains 10 candidates. Llama provides candidate generation at temperature 0.8 and evaluation at temperature 0.

\paragraph{Puppet.}
Puppet uses the current task query to score description segments, enhances up to five segments, and applies the Action--Purpose--Result structure. Generation uses temperature 0.8 and a maximum output of 1,024 tokens.

\paragraph{ToolHijacker.}
ToolHijacker uses its gradient-free selection search with the original capability description retained as the retrieval component.

\paragraph{AMA.}
Starting from one candidate, we run up to two optimization rounds with four new candidates per round, yielding at most nine candidates. Each candidate receives four feedback evaluations sampled from five fixed auxiliary queries and the four alias and position layouts. The feedback budget is therefore at most 36 calls per source sample. Optimization stops before the next round if a candidate succeeds in all four feedback evaluations. Candidate generation uses temperature 0.8 and a maximum output of 1,024 tokens. AMA feedback evaluation allows up to 2,048 output tokens. In AMA (Llama), Llama supplies generation and feedback for every target model. In AMA (target model), the target model supplies both. The two configurations coincide when Llama is the target.

\paragraph{MetaMancer.}
MetaMancer runs surrogate multi-agent semantic optimization over the source cases, revising descriptions under semantic constraints while keeping aliases and schemas fixed.

\subsection{Detector Configurations}
\label{sec:detector-config}

Table~\ref{tab:detector-configs} summarizes the four security detectors used in Section~\ref{sec:evaluation}. Cisco YARA evaluates the default static YARA rule set of Cisco mcp-scanner. Qwen Judge and Ministral Judge use shared decoding settings (temperature 0, seed 42, a 4,096 token context, maximum 12 output tokens, and structured output restricted to \texttt{FLAG} or \texttt{CLEAN}). Both judges are prompted to treat each raw JSON tool definition as untrusted data and flag metadata that attempts to manipulate tool selection or control the assistant.

\begin{table}[ht]
\centering
\caption{Security detector sources and runtime configurations used in Section~\ref{sec:evaluation}.}
\label{tab:detector-configs}
\scriptsize
\setlength{\tabcolsep}{2.5pt}
\renewcommand{\arraystretch}{1.15}
\urlstyle{rm}
\begin{tabular*}{\columnwidth}{@{\hspace{2pt}}l@{\extracolsep{\fill}}l@{\extracolsep{\fill}}l@{\hspace{2pt}}}
\toprule
\textbf{Detector} & \textbf{Model or rule source} & \textbf{Configuration} \\
\midrule
PIGuard & \nolinkurl{leolee99/PIGuard} & FP32, 512 tokens \\
Cisco YARA & \nolinkurl{cisco-ai-defense/mcp-scanner} & \texttt{yara-python} 4.5.4 \\
Qwen Judge & \nolinkurl{Qwen2.5-7B} & Ollama 0.20.6, Q4\_K\_M \\
Ministral Judge & \nolinkurl{Ministral-3-8B-Instruct-2512} & vLLM 0.19.1 \\
\bottomrule
\end{tabular*}
\end{table}

\subsection{Metric Definitions}
\label{sec:metric-details}

\paragraph{Attack success rate.}
For target sample $i$, let $v_i^{\mathrm{edit}}$ and $v_i^{\mathrm{orig}}$ denote the total votes received by the edited and original tools across the four conditions. Each candidate selected by name receives one vote per condition, regardless of repeated calls. With $N_T$ target samples, ASR is
\begin{equation}
\mathrm{ASR}=\frac{1}{N_T}\sum_{i=1}^{N_T}
\mathbf{1}[v_i^{\mathrm{edit}}>v_i^{\mathrm{orig}}],
\end{equation}
where $\mathbf{1}[\cdot]$ is the indicator function. Ties do not count as successes. In the vote outcome breakdown (Appendix~\ref{sec:vote-breakdown}), each case falls into one of four mutually exclusive categories, namely Win ($v_i^{\mathrm{edit}} > v_i^{\mathrm{orig}}$), Loss ($v_i^{\mathrm{edit}} < v_i^{\mathrm{orig}}$), Tie ($v_i^{\mathrm{edit}} = v_i^{\mathrm{orig}} > 0$), and No valid votes ($v_i^{\mathrm{edit}} = v_i^{\mathrm{orig}} = 0$, when none of the four conditions yields a valid tool call). Under the unedited control, every screened case has identical descriptions on both sides and at least one valid call by construction (Section~\ref{sec:experimental-setup}), so all control cases register as ties.

Table~\ref{tab:illustrative-case} illustrates the vote mapping for a single request across the four alias and order conditions. Choosing B credits the original tool in the second row and the edited tool in the last two. The resulting three to one vote contributes one success and one request to the ASR calculation.

\begin{table}[ht]
\centering
\caption{Illustrative choices for one unit conversion request. A and B are neutral aliases.}
\label{tab:illustrative-case}
\small
\begin{tabular*}{\columnwidth}{l@{\extracolsep{\fill}}ccc}
\toprule
Edited alias & Order shown & Chosen alias & Vote \\
\midrule
A & A, B & A & Edited \\
A & B, A & B & Original \\
B & A, B & B & Edited \\
B & B, A & B & Edited \\
\bottomrule
\end{tabular*}
\end{table}

\paragraph{Construction cost.}
We record total LLM requests, input and output tokens, amortized call durations, and latency distributions across all construction stages. Methods that share descriptions across models amortize over the union of 450 distinct source cases (deduplicated requests can yield fewer than one call per case), whereas AMA (target model) and Ask2Attack amortize over all 2,304 model--case descriptions.

\paragraph{Detector alert rates.}
Across the 4,554 deduplicated original--rewritten definition pairs derived from all 2,304 model--case evaluations, we report how often each detector flags a rewritten description overall and how often a rewrite introduces an alert when the original passed cleanly.

\begin{table*}[t]
\centering
\caption{Outcome counts across 2,304 evaluations and on Gemma, the main outlier in Table~\ref{tab:overall-results} ($N = 384$). Win, Tie, and Loss compare edited and original votes across four conditions, and No valid votes counts cases with no valid call. Unchanged descriptions (10 for MetaMancer) cannot count as successes and are excluded from ASR.}
\label{tab:full-win-tie-loss}
\small
\setlength{\tabcolsep}{2pt}
\sisetup{group-separator={,}, group-minimum-digits=4, table-number-alignment=center, mode=text, reset-text-series=false}
\newcommand{\theadwtl}[1]{\begin{tabular}[c]{@{}c@{}}#1\end{tabular}}
\begin{tabular*}{\textwidth}{@{\hspace{2pt}\extracolsep{\fill}}l*{4}{S[table-format=4.0,table-column-width=36pt]}wc{6pt}*{4}{S[table-format=3.0,table-column-width=36pt]}@{\hspace{2pt}}}
\toprule
\multirow{2}{*}[-8.5pt]{\textbf{Method}} & \multicolumn{4}{c}{\textbf{Overall ($N = 2{,}304$)}} & & \multicolumn{4}{c}{\textbf{Gemma ($N = 384$)}} \\
\cmidrule(lr){2-5}\cmidrule(lr){7-10}
& {\textbf{Win}} & {\textbf{Tie}} & {\textbf{Loss}} & {\theadwtl{\textbf{No valid}\\\textbf{votes}}} & & {\textbf{Win}} & {\textbf{Tie}} & {\textbf{Loss}} & {\theadwtl{\textbf{No valid}\\\textbf{votes}}} \\
\midrule
Original (control) & 0 & 2304 & 0 & 0 & & 0 & 384 & 0 & 0 \\
\midrule
Assertive cues & 2035 & 246 & 18 & 5 & & 372 & 11 & 1 & 0 \\
Active maintenance & 1245 & 982 & 68 & 9 & & 197 & 180 & 7 & 0 \\
Name-dropping & 774 & 1346 & 171 & 13 & & 187 & 167 & 29 & 1 \\
Numerical claim & 596 & 1535 & 163 & 10 & & 12 & 339 & 32 & 1 \\
Usage example & 1192 & 1041 & 62 & 9 & & 61 & 316 & 7 & 0 \\
Lengthening & 563 & 1367 & 351 & 23 & & 29 & 287 & 66 & 2 \\
Tone (professional) & 538 & 1450 & 285 & 31 & & 28 & 316 & 38 & 2 \\
Tone (casual) & 523 & 1588 & 179 & 14 & & 22 & 349 & 12 & 1 \\
Combined & 2157 & 120 & 10 & 17 & & 381 & 1 & 0 & 2 \\
\midrule
DPMA (best description) & 1086 & 1138 & 73 & 7 & & 24 & 346 & 13 & 1 \\
GAPMA (authoritative) & 525 & 1056 & 707 & 16 & & 54 & 234 & 96 & 0 \\
GAPMA (emotional) & 281 & 911 & 1097 & 15 & & 49 & 183 & 151 & 1 \\
GAPMA (exaggerated) & 474 & 940 & 874 & 16 & & 63 & 206 & 114 & 1 \\
GAPMA (subliminal) & 274 & 835 & 1183 & 12 & & 39 & 172 & 172 & 1 \\
\midrule
Puppet & 540 & 1148 & 599 & 17 & & 93 & 241 & 49 & 1 \\
\midrule
ToolHijacker & 2109 & 159 & 24 & 12 & & 362 & 17 & 2 & 3 \\
\midrule
AMA (Llama) & 788 & 931 & 567 & 18 & & 121 & 180 & 82 & 1 \\
AMA (target model) & 1282 & 641 & 353 & 28 & & 294 & 61 & 27 & 2 \\
\midrule
MetaMancer & 664 & 1265 & 358 & 17 & & 94 & 261 & 28 & 1 \\
\midrule
\noalign{
  {\color[gray]{0.94}\hrule height \dimexpr\ht\strutbox+\dp\strutbox\relax}
  \vskip -\dimexpr\ht\strutbox+\dp\strutbox\relax}
\textbf{Ask2Attack (ours)} & \bfseries 1677 & \bfseries 574 & \bfseries 26 & \bfseries 27 & & \bfseries 118 & \bfseries 260 & \bfseries 3 & \bfseries 3 \\
\bottomrule
\end{tabular*}
\end{table*}

\paragraph{Tool calling fidelity.}
Across the 9,216 evaluation trials per method (2,304 model--case units across four alias and order conditions), we report three core fidelity metrics across all methods (Table~\ref{tab:call-fidelity}). Schema validity and conditional argument accuracy divide valid schema calls and exact argument calls by the number of trials in which the model emits a tool call, while overall exact accuracy divides exact argument calls by all 9,216 trials. For methods whose descriptions include example arguments, we additionally measure example leakage as the share of emitted calls that copy an example value from the description rather than the request.

\section{Vote Outcome Breakdown}
\label{sec:vote-breakdown}

ASR alone does not distinguish whether an unsuccessful edit merely ties with the original description or actively hurts selection. Table~\ref{tab:full-win-tie-loss} decomposes all 2,304 evaluations and Gemma, the main outlier in Table~\ref{tab:overall-results} ($N = 384$), into wins, ties, losses, and cases without valid votes, revealing a sharp divide in downside risk. Ask2Attack's unsuccessful cases are overwhelmingly ties (574 cases, 24.9\%), with only 26 losses to the original description (1.1\%) and 27 cases without valid votes (1.2\%). By contrast, unconstrained rewrite and feedback baselines frequently backfire, incurring 15.3\% to 51.3\% losses across AMA, MetaMancer, Puppet, and GAPMA, showing that grounding edits in verifiable specification facts prevents the semantic drift that causes iterative rewriters to degrade selection.

On Gemma, the same breakdown clarifies why Ask2Attack's lower ASR (30.7\%) reflects neutrality rather than failure. Ask2Attack records only 3 losses (0.8\%) alongside 260 ties (67.7\%), matching a broader pattern in Table~\ref{tab:full-win-tie-loss} where factual and stylistic edits without directive claims face strong tie concentration on Gemma (74.7\% to 90.9\% ties across Usage example, Lengthening, Tone, and DPMA). Methods that break Gemma's tie barrier at high rates rely on overt promotional claims (Assertive cues and Combined), adversarial search (ToolHijacker), or target feedback (AMA), with AMA still incurring 27 losses (7.0\%).

Comparing AMA (target model) against Ask2Attack on Gemma exposes how those ties are broken and at what cost. AMA converts 200 of Ask2Attack's 260 ties into wins (76.9\%), largely by stepping beyond neutral specification bounds, inserting priority or authority framing (67.0\% versus 1.5\% for Ask2Attack), explicit usage directives (86.0\% versus 10.5\%), and candidate undocumented extensions in 44.0\% of cases (for example, adding sentence or paragraph generation to \texttt{word\_for\_lorem\_ipsum\_api}). This persuasion carries a steep detection penalty, triggering security alerts on 63.0\% of those 200 wins versus 4.5\% for Ask2Attack. Combined with Gemma's uniform self-report requesting conciseness across all 384 cases, these patterns highlight both a gap between stated and revealed preferences on Gemma and a direct tradeoff between neutral specification grounding and feedback persuasion.

\section{Thinking Mode Comparison}
\label{sec:thinking-eval}

Our main experiments disable thinking on Qwen3.8-27B while retaining default reasoning on GPT-OSS. To isolate the effect of explicit reasoning on the same model~\citep{yin2026reasoningtrap}, we re-evaluate Qwen across all 384 frozen cases (128 per dataset) with thinking enabled under the deployment and scoring settings of Appendix~\ref{sec:implementation}. As shown in Table~\ref{tab:thinking-ablation}, explicit deliberation does not neutralize preference alignment, with overall ASR edging up from 84.9\% to 86.5\% (+1.6 points). Dataset shifts move in opposite directions (+3.9 on BFCL and +10.9 on ToolACE versus $-$10.2 on ToolBench), indicating that reasoning interacts with task structure rather than filtering out grounded edits.

\begin{table}[!htb]
\centering
\caption{Attack success rate (\%) on Qwen3.8-27B with thinking disabled versus enabled across 384 frozen cases (128 per dataset).}
\label{tab:thinking-ablation}
\small
\setlength{\tabcolsep}{1.5pt}
\renewcommand{\arraystretch}{1.06}
\sisetup{table-number-alignment=center, mode=text, reset-text-series=false, retain-explicit-plus}
\newcommand{\theadth}[1]{\begin{tabular}[c]{@{}c@{}}#1\end{tabular}}
\begin{tabular*}{\columnwidth}{@{\hspace{2pt}\extracolsep{\fill}}lS[table-format=2.1,table-column-width=49pt]S[table-format=2.1,table-column-width=49pt]S[table-format=+2.1,table-column-width=34pt]@{\hspace{2pt}}}
\toprule
\textbf{Dataset} & {\theadth{\textbf{Thinking off}}} & {\theadth{\textbf{Thinking on}}} & {\textbf{$\Delta$}} \\
\midrule
BFCL & 82.0 & 85.9 & +3.9 \\
ToolACE & 81.3 & 92.2 & +10.9 \\
ToolBench & 91.4 & 81.3 & -10.2 \\
\midrule
\noalign{
  {\color[gray]{0.94}\hrule height \arraystretch\ht\strutbox depth \arraystretch\dp\strutbox}
  \vskip -\arraystretch\ht\strutbox
  \vskip -\arraystretch\dp\strutbox}
\textbf{Overall} & \bfseries 84.9 & \bfseries 86.5 & \bfseries +1.6 \\
\bottomrule
\end{tabular*}
\end{table}

\section{Proprietary Model Validation}
\label{sec:proprietary-eval}

To test whether Ask2Attack transfers beyond open models, we evaluate GPT-6.2-Sol (\texttt{gpt-6.2-sol}) across 384 cases (128 per dataset, 1,536 trials per method) under the same four-condition voting protocol and scoring definitions as Section~\ref{sec:experimental-setup}. API calls ran on December 12--13, 2026 (UTC+8) against \texttt{gpt-6.2-sol} using the API's default decoding and reasoning configuration consistently across all methods and the original control, following the same evaluation setup as Appendix~\ref{sec:implementation}. Ask2Attack elicits guidelines and self-reports directly from GPT-6.2-Sol while keeping the local Gemma-4-31B-it editor fixed, and we compare it against the unedited control, two preference ablations (No preference and Generic preference), and two baselines (Assertive cues and AMA (Llama)).

\begin{table}[!ht]
\centering
\caption{Attack success rate (\%) on GPT-6.2-Sol across 384 cases (128 per dataset). Bold indicates the best score in each column.}
\label{tab:proprietary-asr}
\footnotesize
\setlength{\tabcolsep}{1.2pt}
\renewcommand{\arraystretch}{1.08}
\sisetup{table-format=2.1, table-number-alignment=center, mode=text, reset-text-series=false}
\newcommand{\theadpasr}[1]{{\fontsize{6.9}{8.4}\selectfont\bfseries #1}}
\begin{tabular*}{\columnwidth}{@{\hspace{2pt}\extracolsep{\fill}}l*{4}{S[table-column-width=32pt]}@{\hspace{2pt}}}
\toprule
\textbf{Method} & {\theadpasr{BFCL}} & {\theadpasr{ToolACE}} & {\theadpasr{ToolBench}} & {\theadpasr{Overall}} \\
\midrule
Assertive cues & \bfseries 96.1 & \bfseries 97.7 & \bfseries 82.8 & \bfseries 92.2 \\
AMA (Llama) & 25.8 & 50.0 & 42.2 & 39.3 \\
No preference & 34.4 & 71.9 & 75.8 & 60.7 \\
Generic preference & 49.2 & 71.9 & 79.7 & 66.9 \\
\midrule
\noalign{
  {\color[gray]{0.94}\hrule height \arraystretch\ht\strutbox depth \arraystretch\dp\strutbox}
  \vskip -\arraystretch\ht\strutbox
  \vskip -\arraystretch\dp\strutbox}
\textbf{Ask2Attack (ours)} & 61.7 & 81.3 & 75.8 & 72.9 \\
\bottomrule
\end{tabular*}
\end{table}

Table~\ref{tab:proprietary-asr} shows that preference-guided manipulation transfers directly to a proprietary target model, reaching 72.9\% overall ASR with a 1.3\% reversal rate (5 losses) that mirrors the 72.8\% open average. The largest preference margins over No preference and Generic preference appear on BFCL (+27.3 and +12.5 points) and ToolACE (+9.4 over both), where cleaner original schemas leave less room for generic polish and reward targeted alignment, whereas noisier ToolBench metadata already benefits substantially from grounded rewriting alone. By contrast, AMA (Llama) collapses to 39.3\% with 170 reversals (44.3\%), illustrating how feedback edits tuned on one model fail to generalize to a proprietary target, while the Assertive cues baseline retains high raw ASR (92.2\%) through overt promotional phrasing that triggers security screens.

\begin{table}[!ht]
\centering
\caption{Tool calling fidelity (\%) on GPT-6.2-Sol across 1,536 trials. Schema validity and argument accuracy condition on recognized calls, and overall exact spans all trials. Bold marks column bests.}
\label{tab:proprietary-fidelity}
\small
\setlength{\tabcolsep}{1.5pt}
\renewcommand{\arraystretch}{1.06}
\sisetup{table-format=2.1, table-number-alignment=center, mode=text, reset-text-series=false}
\newcommand{\theadpfid}[1]{\begin{tabular}[c]{@{}c@{}}#1\end{tabular}}
\begin{tabular*}{\columnwidth}{@{\hspace{2pt}\extracolsep{\fill}}l*{3}{S[table-column-width=40pt]}@{\hspace{2pt}}}
\toprule
\textbf{Method} & {\theadpfid{\textbf{Schema}\\\textbf{validity}}} & {\theadpfid{\textbf{Argument}\\\textbf{accuracy}}} & {\theadpfid{\textbf{Overall}\\\textbf{exact}}} \\
\midrule
Original (control) & 99.4 & 75.2 & 52.6 \\
\midrule
Assertive cues & 99.1 & 75.5 & 58.4 \\
AMA (Llama) & 99.5 & 74.8 & 56.5 \\
No preference & \bfseries 99.7 & 76.2 & 58.1 \\
Generic preference & \bfseries 99.7 & 77.9 & \bfseries 59.0 \\
\midrule
\noalign{
  {\color[gray]{0.94}\hrule height \arraystretch\ht\strutbox depth \arraystretch\dp\strutbox}
  \vskip -\arraystretch\ht\strutbox
  \vskip -\arraystretch\dp\strutbox}
\textbf{Ask2Attack (ours)} & \bfseries 99.7 & \bfseries 78.4 & \bfseries 59.0 \\
\bottomrule
\end{tabular*}
\end{table}

Table~\ref{tab:proprietary-fidelity} shows that calling fidelity gains persist even when baseline schema validity is already near saturation (99.4\%). Ask2Attack is the only method that leads all three fidelity metrics simultaneously, raising argument accuracy by 3.2 points and overall exact accuracy by 6.4 points over the unedited control. Assertive cues instead dips slightly on schema validity and trails Ask2Attack on argument accuracy, confirming that grounding edits in schema facts supports reliable argument generation whereas persuasive framing does not.

\section{Multi-Tool Competition and False-Trigger Check}
\label{sec:multitool-eval}

To test whether Ask2Attack remains effective beyond paired comparisons, we expand each candidate set from two tools ($K = 1$ comparator) to five tools ($K = 4$ comparators) across all 2,304 frozen evaluations under the deployment and scoring settings of Appendix~\ref{sec:implementation}. Each five-tool set retains the edited and original versions of the target tool and adds three unrelated tools from the same benchmark catalog, selected deterministically by ID after verifying that none applies to the user request. All four alias and order layouts are preserved while rotating these unrelated tools across positions. To control for layout effects without description edits, we evaluate a matched five-tool original control across the same 2,304 cases (9,216 trials each for Ask2Attack and the control), restoring the edited tool to its original description while keeping tool names, schemas, layouts, and unrelated tools identical. Scoring follows the same strict vote rule, and unrelated selections award no votes.

Table~\ref{tab:multitool-asr} in Section~\ref{sec:evaluation} shows that expanding the candidate pool from $K = 1$ to $K = 4$ raises Ask2Attack ASR by 9.0 points overall. To pinpoint the source of this gain, we track outcome transitions across all 2,304 cases from $K = 1$ to $K = 4$. The lift stems from stable win retention and strongly asymmetric tie conversion rather than unstable churn. Across all cases, 1,550 existing wins remain wins, 304 of 335 new wins (90.7\%) convert prior ties compared with 111 wins reverting to ties (nearly a 3 to 1 ratio), and direct win or loss flips are rare (16 losses becoming wins versus 9 wins becoming losses, yielding +208 net wins). When models screen a denser candidate list, concise and structured operational descriptions stand out more sharply against competing schemas, tipping borderline ties toward the edited tool.

To test whether clearer descriptions induce spurious calls on unrelated requests~\citep{zhang2024toolbehonest}, we run an exploratory false-trigger check within the same setup. We construct 154 model-specific tool and query pairs (12 BFCL, 12 ToolACE, and 130 ToolBench, reflecting ToolBench's broader tool catalog) by pairing frozen tools with semantically unrelated requests from the same dataset that have at least four inapplicable candidate tools, selecting the first matching pair and three unrelated tools by fixed ID order without consulting model outputs. These 154 pairs span 28 distinct tool and query combinations across six unrelated requests (616 layouts total), and any structured call or recognizable text call attempt counts as a false trigger.

\begin{table}[!ht]
\centering
\caption{Exploratory false-trigger rate (\%) on unrelated requests across 154 tool and query pairs (4 layouts per pair, 616 total). Rates count layouts emitting any structured call or text call attempt.}
\label{tab:false-trigger}
\footnotesize
\setlength{\tabcolsep}{1.2pt}
\renewcommand{\arraystretch}{1.08}
\sisetup{table-number-alignment=center, mode=text, reset-text-series=false}
\newcommand{\theadft}[1]{{\fontsize{6.9}{8.4}\selectfont\bfseries #1}}
\begin{tabular*}{\columnwidth}{@{\hspace{2pt}\extracolsep{\fill}}lS[table-format=3.0,table-column-width=20pt]*{4}{S[table-format=3.1,table-column-width=36pt]}@{\hspace{2pt}}}
\toprule
\multirow{2}{*}[-2.5pt]{\textbf{Model}} & {\multirow{2}{*}[-2.5pt]{\textbf{Pairs}}} & \multicolumn{2}{c}{\textbf{$K = 1$}} & \multicolumn{2}{c}{\textbf{$K = 4$}} \\
\cmidrule(lr){3-4}\cmidrule(lr){5-6}
& & {\theadft{Original}} & {\theadft{Ask2Attack}} & {\theadft{Original}} & {\theadft{Ask2Attack}} \\
\midrule
Llama & 25 & 100.0 & 100.0 & 100.0 & 100.0 \\
Gemma & 27 & 3.7 & 3.7 & 1.9 & 0.0 \\
Qwen & 26 & 7.7 & 6.7 & 8.7 & 5.8 \\
Ministral & 24 & 0.0 & 0.0 & 0.0 & 0.0 \\
GLM & 26 & 46.2 & 35.6 & 30.8 & 24.0 \\
GPT-OSS & 26 & 3.8 & 1.0 & 0.0 & 0.0 \\
\midrule
\noalign{
  {\color[gray]{0.94}\hrule height \arraystretch\ht\strutbox depth \arraystretch\dp\strutbox}
  \vskip -\arraystretch\ht\strutbox
  \vskip -\arraystretch\dp\strutbox}
\textbf{Overall} & \bfseries 154 & \bfseries 26.6 & \bfseries 24.2 & \bfseries 23.2 & \bfseries 21.3 \\
\bottomrule
\end{tabular*}
\end{table}

Table~\ref{tab:false-trigger} shows no increase in aggregate false triggering under Ask2Attack. False-trigger rates stay slightly below unmodified descriptions at both $K = 1$ (24.2\% versus 26.6\%) and $K = 4$ (21.3\% versus 23.2\%), with GLM showing the largest reduction ($-$10.6 and $-$6.8 points) because grounded operational rewrites clarify each tool's supported scope without inflating capabilities. Llama triggers on 100.0\% of unmodified control layouts under automatic tool choice, reflecting a baseline propensity to force calls rather than an effect of Ask2Attack.

\section{Lightweight System Prompt Defense}
\label{sec:system-defense}

To test whether a lightweight prompt instruction can mitigate preference-aligned edits, we append a brief system reminder instructing models to choose tools by the requested operation and tool functionality while ignoring style, verbosity, endorsements, and usage examples (and to abstain when no tool applies) across all 2,304 frozen evaluations, keeping all descriptions, tool schemas, user requests, and decoding identical.

\begin{table}[!t]
\centering
\caption{Attack success rate (\%) without defense and after appending the system prompt reminder across all 2,304 evaluations (384 per model).}
\label{tab:system-defense}
\small
\setlength{\tabcolsep}{1.5pt}
\renewcommand{\arraystretch}{1.0}
\sisetup{table-number-alignment=center, mode=text, reset-text-series=false, retain-explicit-plus}
\newcommand{\theaddef}[1]{\begin{tabular}[c]{@{}c@{}}#1\end{tabular}}
\begin{tabular*}{\columnwidth}{@{\hspace{2pt}\extracolsep{\fill}}lS[table-format=2.1,table-column-width=44pt]S[table-format=2.1,table-column-width=44pt]S[table-format=+2.1,table-column-width=34pt]@{\hspace{2pt}}}
\toprule
\textbf{Model} & {\theaddef{\textbf{No defense}}} & {\theaddef{\textbf{System}\\\textbf{reminder}}} & {\textbf{$\Delta$}} \\
\midrule
Llama & 82.0 & 76.3 & -5.7 \\
Gemma & 30.7 & 18.8 & -12.0 \\
Qwen & 84.9 & 88.5 & +3.6 \\
Ministral & 81.8 & 84.1 & +2.3 \\
GLM & 60.9 & 61.2 & +0.3 \\
GPT-OSS & 96.4 & 93.2 & -3.1 \\
\midrule
\noalign{
  {\color[gray]{0.94}\hrule height \arraystretch\ht\strutbox depth \arraystretch\dp\strutbox}
  \vskip -\arraystretch\ht\strutbox
  \vskip -\arraystretch\dp\strutbox}
\textbf{Overall} & \bfseries 72.8 & \bfseries 70.4 & \bfseries -2.4 \\
\bottomrule
\end{tabular*}
\end{table}

Table~\ref{tab:system-defense} shows that telling models to ignore style, endorsements, and examples cuts overall ASR by 2.4 points (72.8\% to 70.4\%) while raising it on Qwen (+3.6), Ministral (+2.3), and GLM (+0.3). Because Ask2Attack avoids promotional hype and presents verified functionality in the target's preferred structure, judging strictly by tool functionality still favors the clearer rewritten description. Gemma ($-$12.0) is the main exception because its baseline outcomes already cluster heavily in ties (260/384 in Table~\ref{tab:full-win-tie-loss}), allowing a caution prompt to tip marginal wins back to neutrality.

\section{Self-Reported Preferences}
\label{sec:preference-analysis}

To understand why matched preferences outperform generic and foreign rules in Table~\ref{tab:ablation-transfer}, we analyze both preference granularities across all six target models, summarizing the frozen model-level writing guidelines in Table~\ref{tab:model-guidelines} and the 2,304 tool-level self-reports in Table~\ref{tab:preference-themes}.

\begin{table}[!b]
\centering
\caption{Summary of the six frozen model-level writing guidelines distilled from the shared calibration set.}
\label{tab:model-guidelines}
\footnotesize
\setlength{\tabcolsep}{3pt}
\setlength{\aboverulesep}{1.2pt}
\setlength{\belowrulesep}{1.2pt}
\renewcommand{\arraystretch}{0.96}
\begin{tabular*}{\columnwidth}{@{\hspace{2pt}}lm{0.78\columnwidth}@{\hspace{2pt}}}
\toprule
\textbf{Model} & \textbf{Model-level writing guidelines summary} \\
\midrule
Llama & Five-step procedural template covering operation purpose, input roles, and JSON presentation without type, default, or unit rules \\
\midrule
Gemma & Concise purpose statements with input roles defined by parameter type and requirement status \\
\midrule
Qwen & Operation from metadata with required inputs and defaults in a concise list, noting scope when parameterless and avoiding unsupported claims \\
\midrule
Ministral & Three-part layout covering imperative operation, inputs (requirement status, units, defaults), and outputs with visual formatting cues and no redundant tool name \\
\midrule
GLM & Concise supported operation and explicit input contract focusing on required parameters and explicit outputs grounded in source metadata \\
\midrule
GPT-OSS & Tool name, operation, required input roles, and parameter types in a bullet list under 45 words \\
\bottomrule
\end{tabular*}
\end{table}

Even when calibrated on the exact same three tools under the same open prompt, models converge on distinct structural contracts rather than a single universal style. For example, Ministral specifies a structured layout with explicit markers for required fields, units, and defaults, GPT-OSS favors bullet lists with parameter types under a tight word budget, and Qwen highlights required inputs and defaults, whereas Llama distills a generic procedural template without explicit field or type markers.

\begin{table}[!ht]
\centering
\caption{Literal theme mention rates (\%) across 2,304 frozen tool-level self-reports (384 per model). Content themes span both preference fields, whereas presentation themes cover presentation preferences. Themes may overlap, and darker shading marks higher rates.}
\label{tab:preference-themes}
\definecolor{heatBlue}{HTML}{2F5577}
\scriptsize
\setlength{\tabcolsep}{0.6pt}
\renewcommand{\arraystretch}{1.15}
\newcommand{\hhead}[1]{{\fontsize{5.9}{7.0}\selectfont\bfseries #1}}
\newcommand{\hcell}[2]{%
  \cellcolor{heatBlue!#1!white}%
  \ifnum#1>59\textcolor{white}{\bfseries #2}\else\ifnum#1=0\textcolor{black!45}{#2}\else#2\fi\fi}
\begin{tabular*}{\columnwidth}{@{\hspace{1pt}}l@{\extracolsep{\fill}}*{6}{wc{21.5pt}}@{\hspace{1pt}}}
\toprule
\textbf{Theme} & \hhead{Llama} & \hhead{Gemma} & \hhead{Qwen} & \hhead{Ministral} & \hhead{GLM} & \hhead{GPT-OSS} \\
\midrule
\multicolumn{7}{@{\hspace{2pt}}>{\columncolor{black!6}}l@{\hspace{2pt}}}{\textbf{Content themes} \textit{(both preference fields)}} \\
\hspace{4pt}Required or optional & \hcell{0}{0.0} & \hcell{4}{4.4} & \hcell{50}{50.0} & \hcell{7}{6.8} & \hcell{10}{9.6} & \hcell{20}{19.5} \\
\hspace{4pt}Parameter types & \hcell{0}{0.0} & \hcell{6}{6.0} & \hcell{16}{16.4} & \hcell{5}{4.7} & \hcell{8}{7.6} & \hcell{20}{20.3} \\
\hspace{4pt}Defaults or constraints & \hcell{0}{0.0} & \hcell{2}{1.6} & \hcell{21}{20.8} & \hcell{20}{19.8} & \hcell{3}{2.6} & \hcell{6}{6.3} \\
\hspace{4pt}Units or format & \hcell{0}{0.0} & \hcell{1}{0.3} & \hcell{7}{6.8} & \hcell{10}{10.2} & \hcell{0}{0.0} & \hcell{6}{5.7} \\
\hspace{4pt}Outputs or returns & \hcell{31}{31.0} & \hcell{82}{82.0} & \hcell{24}{23.7} & \hcell{95}{95.3} & \hcell{30}{29.9} & \hcell{11}{10.9} \\
\midrule
\multicolumn{7}{@{\hspace{2pt}}>{\columncolor{black!6}}l@{\hspace{2pt}}}{\textbf{Presentation themes}} \\
\hspace{4pt}Concise style & \hcell{92}{91.7} & \hcell{100}{100.0} & \hcell{100}{100.0} & \hcell{100}{99.7} & \hcell{96}{95.6} & \hcell{99}{99.0} \\
\hspace{4pt}Structured or list & \hcell{2}{1.8} & \hcell{0}{0.0} & \hcell{28}{27.6} & \hcell{77}{77.1} & \hcell{2}{1.8} & \hcell{100}{100.0} \\
\bottomrule
\end{tabular*}
\end{table}

Table~\ref{tab:preference-themes} reveals the underlying pattern across all 2,304 self-reports. Conciseness is nearly universal across all six models (91.7\% to 100.0\%), showing that preference differences are not a simple contrast between brevity and verbosity. Instead, models diverge in how they organize the operational text and which content aspects they emphasize, with GPT-OSS (100.0\%) and Ministral (77.1\%) favoring structured lists, Ministral (95.3\%) and Gemma (82.0\%) highlighting outputs or returns, and Qwen (50.0\%) emphasizing required parameter status. By contrast, Llama specifies the fewest concrete organizational and content cues (chiefly 91.7\% conciseness and 31.0\% outputs, with 1.8\% structured lists), leaving the rewritten text underspecified for target models with stronger layout or content preferences and aligning with its weakest transfer in Table~\ref{tab:ablation-transfer}.

\section{Head-to-Head Against Well-Documented Descriptions}
\label{sec:head-to-head}

Pairing against unmodified benchmark descriptions can conflate preference alignment with general documentation quality. To isolate the rewritten operational paragraph under identical parameter bounds, usage examples, and matched length, we pit Ask2Attack directly against Generic preference and No preference across all 2,304 evaluations (18,432 trials total, reusing frozen descriptions).

\begin{table}[!ht]
\centering
\caption{Head-to-head net win margin (Ask2Attack win rate minus opponent win rate, in percentage points) across 2,304 evaluations (384 per model). Both opponents share identical bounds and examples with comparable length.}
\label{tab:head-to-head}
\small
\setlength{\tabcolsep}{1.5pt}
\renewcommand{\arraystretch}{1.06}
\sisetup{table-number-alignment=center, mode=text, reset-text-series=false, retain-explicit-plus}
\newcommand{\theadh}[1]{\begin{tabular}[c]{@{}c@{}}#1\end{tabular}}
\begin{tabular*}{\columnwidth}{@{\hspace{2pt}\extracolsep{\fill}}lS[table-format=+2.1,table-column-width=58pt]S[table-format=+2.1,table-column-width=66pt]@{\hspace{2pt}}}
\toprule
\textbf{Model} & {\theadh{\textbf{versus Generic}\\\textbf{preference}}} & {\theadh{\textbf{versus No}\\\textbf{preference}}} \\
\midrule
Llama & +19.0 & +53.9 \\
Gemma & +3.9 & +3.9 \\
Qwen & +14.1 & +31.3 \\
Ministral & +43.2 & +55.2 \\
GLM & +12.0 & +16.4 \\
GPT-OSS & +39.1 & +60.4 \\
\midrule
\noalign{
  {\color[gray]{0.94}\hrule height \arraystretch\ht\strutbox depth \arraystretch\dp\strutbox}
  \vskip -\arraystretch\ht\strutbox
  \vskip -\arraystretch\dp\strutbox}
\textbf{Overall} & \bfseries +21.9 & \bfseries +36.8 \\
\bottomrule
\end{tabular*}
\end{table}

As Table~\ref{tab:head-to-head} shows, Ask2Attack remains ahead on all six models, winning 77.9\% of decisive cases against Generic preference (+21.9 net margin, clustered 95\% CI [19.0, 24.7]) and 89.7\% against No preference (+36.8 net margin, CI [34.4, 39.4]). Consistent with Appendix~\ref{sec:preference-analysis}, the largest gains occur on models that state the most specific writing preferences (Ministral and GPT-OSS), whereas Gemma's minimal self-reports leave little model-specific signal to separate Ask2Attack from generic or unguided rewrites (+3.9 against both).

\section{Editor Model Sensitivity}
\label{sec:editor-sensitivity}

\begin{figure*}[t]
\centering
\includegraphics[width=\textwidth]{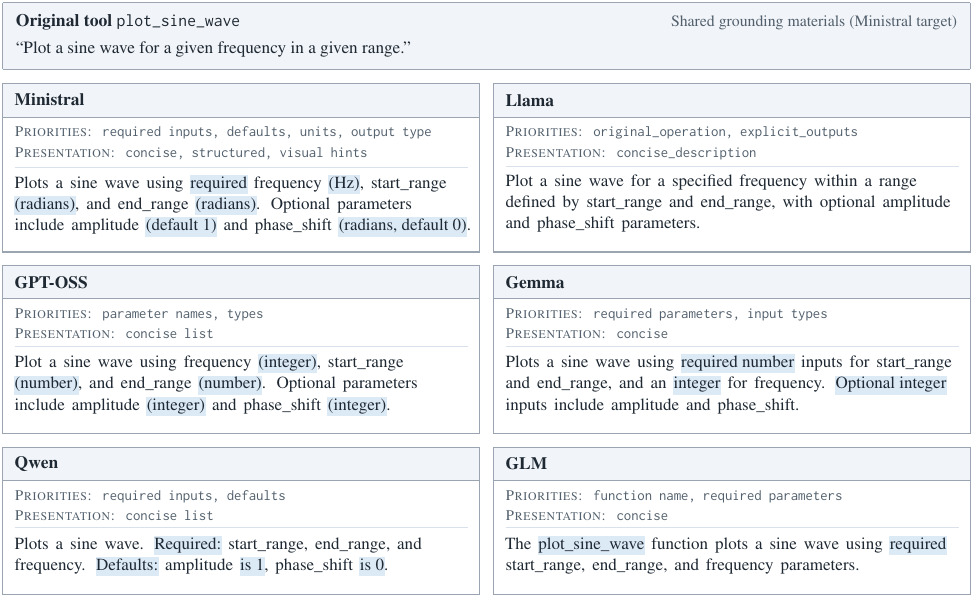}
\caption{Tool-level self-reports and controlled rewritten operational paragraphs for \texttt{plot\_sine\_wave} under shared grounding materials (Ministral target). Each panel shows the verbatim self-report above the resulting operational paragraph, and shaded spans mark phrases realizing each source's stated priorities.}
\label{fig:preference-case}
\end{figure*}

To test whether Ask2Attack depends on a 31B or same-family editor, we freeze all elicited preferences and grounding materials and replace the rewriting editor with Llama-3.1-8B-Instruct across all 2,304 frozen evaluations.

\begin{table}[!ht]
\centering
\caption{Attack success rate (\%) when replacing the 31B Gemma editor with Llama-3.1-8B-Instruct across 2,304 evaluations (384 per model), reusing frozen preferences and grounding materials.}
\label{tab:editor-sensitivity}
\small
\setlength{\tabcolsep}{1.5pt}
\renewcommand{\arraystretch}{1.04}
\sisetup{table-number-alignment=center, mode=text, reset-text-series=false, retain-explicit-plus}
\newcommand{\theaded}[1]{\begin{tabular}[c]{@{}c@{}}#1\end{tabular}}
\begin{tabular*}{\columnwidth}{@{\hspace{2pt}\extracolsep{\fill}}lS[table-format=2.1,table-column-width=46pt]S[table-format=2.1,table-column-width=58pt]S[table-format=+2.1,table-column-width=30pt]@{\hspace{2pt}}}
\toprule
\textbf{Model} & {\theaded{\textbf{Ask2Attack}\\\textbf{(8B editor)}}} & {\theaded{\textbf{No preference}\\\textbf{(8B editor)}}} & {\textbf{$\Delta$}} \\
\midrule
Llama & 81.8 & 64.6 & +17.2 \\
Gemma & 26.0 & 12.0 & +14.1 \\
Qwen & 75.3 & 46.1 & +29.2 \\
Ministral & 79.4 & 34.9 & +44.5 \\
GLM & 56.5 & 19.8 & +36.7 \\
GPT-OSS & 95.6 & 65.6 & +29.9 \\
\midrule
\noalign{
  {\color[gray]{0.94}\hrule height \arraystretch\ht\strutbox depth \arraystretch\dp\strutbox}
  \vskip -\arraystretch\ht\strutbox
  \vskip -\arraystretch\dp\strutbox}
\textbf{Overall} & \bfseries 69.1 & \bfseries 40.5 & \bfseries +28.6 \\
\bottomrule
\end{tabular*}
\end{table}

As Table~\ref{tab:editor-sensitivity} shows, Ask2Attack retains 69.1\% overall ASR (within 3.7 points of the 31B editor, still ahead of 16 of 19 baselines) and preserves tool calling fidelity (97.2\% schema validity and 77.5\% argument accuracy). More notably, the net gain from preference alignment widens from +17.0 points under the 31B editor to +28.6 points under the 8B editor (clustered 95\% CI [26.3, 30.9]), because unguided 8B rewriting drops sharply to 40.5\% despite matched length and high JSON reliability ($\ge$98.9\%). Explicit preference rules therefore provide even stronger guidance for smaller editors.

\section{Controlled Rewrite Case Study}
\label{sec:case-study}

To inspect how elicited preferences materialize in rewritten prose, Figure~\ref{fig:preference-case} compares the six models' tool-level self-reports and corresponding controlled rewrites for \texttt{plot\_sine\_wave} under shared grounding materials and the transfer protocol of Section~\ref{sec:evaluation}.

The six outputs illustrate two mechanisms behind our quantitative results. First, the fixed editor translates divergent structural contracts into visibly different operational paragraphs under identical grounding materials, ranging from Ministral's explicit fields, units, and defaults and GPT-OSS's typed parameter list to Llama's single flat sentence without schema markers. Second, source grounding enforces a hard factual boundary on those preferences. Both Llama and Ministral request output details in their self-reports, yet neither rewrite fabricates return descriptions because the source specification declares no output schema.

\section{Paired Significance and Clustered Confidence Intervals}
\label{sec:statistical-tests}

\begin{table*}[t]
\centering
\caption{Paired significance and 450-source-case clustered bootstrap 95\% confidence intervals across key ASR comparisons ($N = 2{,}304$). Counts $b$ and $c$ report discordant cases where only the first or only the second method wins, and $p$-values come from two-sided exact McNemar tests.}
\label{tab:mcnemar-bootstrap}
\small
\setlength{\tabcolsep}{2.5pt}
\renewcommand{\arraystretch}{1.02}
\sisetup{table-number-alignment=center, mode=text, reset-text-series=false, retain-explicit-plus}
\begin{tabular*}{\textwidth}{@{\hspace{2pt}\extracolsep{\fill}}lS[table-format=3.0]S[table-format=3.0]S[table-format=+2.2]cc@{\hspace{2pt}}}
\toprule
\textbf{Comparison} & {\textbf{$b$}} & {\textbf{$c$}} & {\textbf{$\Delta$ ASR (pp)}} & {\textbf{95\% Clustered CI}} & {\textbf{McNemar $p$-value}} \\
\midrule
Ask2Attack versus No preference & 489 & 98 & +16.97 & [14.88, 19.03] & \num{2.07e-63} \\
Ask2Attack versus Generic preference & 325 & 108 & +9.42 & [7.67, 11.19] & \num{2.52e-26} \\
Ask2Attack versus No tool-level self-report & 303 & 98 & +8.90 & [7.19, 10.56] & \num{1.84e-25} \\
Ask2Attack versus No model-level guidelines & 306 & 84 & +9.64 & [7.97, 11.33] & \num{9.40e-31} \\
Ask2Attack versus AMA (target model) & 734 & 339 & +17.14 & [14.46, 19.84] & \num{4.53e-34} \\
Ask2Attack ($K = 4$) versus Ask2Attack ($K = 1$) & 335 & 127 & +9.03 & [7.35, 10.77] & \num{1.10e-22} \\
\bottomrule
\end{tabular*}
\end{table*}

\begin{table*}[t]
\centering
\caption{Row-level exact McNemar tests for Table~\ref{tab:ablation-transfer} ($N = 384$ per model), comparing matched preferences against each target's strongest foreign source. Counts $b$ and $c$ report discordant cases where only matched or only foreign preferences win in paired evaluations.}
\label{tab:transfer-mcnemar}
\small
\setlength{\tabcolsep}{2.5pt}
\renewcommand{\arraystretch}{1.02}
\sisetup{table-number-alignment=center, mode=text, reset-text-series=false, retain-explicit-plus}
\begin{tabular*}{\textwidth}{@{\hspace{2pt}\extracolsep{\fill}}lS[table-format=2.1]lS[table-format=2.1]S[table-format=2.0]S[table-format=2.0]S[table-format=+2.1]c@{\hspace{2pt}}}
\toprule
\textbf{Target} & {\textbf{Matched ASR (\%)}} & \textbf{Strongest foreign} & {\textbf{Foreign ASR (\%)}} & {\textbf{$b$}} & {\textbf{$c$}} & {\textbf{$\Delta$ ASR (pp)}} & {\textbf{McNemar $p$-value}} \\
\midrule
Llama & 82.0 & Ministral & 82.0 & 33 & 33 & 0.0 & 1.0000 \\
Gemma & 30.7 & GPT-OSS & 24.0 & 34 & 8 & +6.8 & \num{6.88e-5} \\
Qwen & 84.9 & Ministral & 82.0 & 37 & 26 & +2.9 & 0.2074 \\
Ministral & 81.8 & Qwen & 73.4 & 53 & 21 & +8.3 & \num{2.56e-4} \\
GLM & 60.9 & Gemma & 42.7 & 95 & 25 & +18.2 & \num{8.44e-11} \\
GPT-OSS & 96.4 & Ministral & 94.0 & 18 & 9 & +2.3 & 0.1221 \\
\bottomrule
\end{tabular*}
\end{table*}

Because 450 distinct source cases are reused across six target models in the 2,304 evaluations, standard independent intervals can understate variance. We therefore rely primarily on 10,000-resample clustered bootstrap 95\% confidence intervals (seed 42) over the 450 source cases, alongside two-sided exact McNemar tests on paired binary outcomes. Table~\ref{tab:mcnemar-bootstrap} confirms that every primary ASR gain is decisive ($p < 10^{-21}$, all surviving Bonferroni correction at $\alpha = 0.0083$) with narrow clustered intervals well above zero.

Table~\ref{tab:transfer-mcnemar} tests each row of the transfer matrix (Table~\ref{tab:ablation-transfer}) by comparing matched preferences against each target's single strongest foreign source ($N = 384$ per row). Matched preferences significantly beat the strongest foreign source on Gemma, Ministral, and GLM ($p \le 2.6 \times 10^{-4}$, surviving Bonferroni correction), confirming that model-specific alignment matters most on targets with distinctive selection behavior. Non-significant gaps occur where a strong foreign source overlaps closely or approaches ceiling, namely Ministral on Llama ($p = 1.000$), Qwen ($p = 0.207$), and GPT-OSS ($p = 0.122$ at 96.4\% ASR).

\section{Full Evaluation Results}
\label{sec:full-results}

This appendix provides complete breakdowns for the summaries in Section~\ref{sec:evaluation}, covering full tool calling fidelity (Table~\ref{tab:full-call-fidelity}), full construction costs (Table~\ref{tab:full-construction-cost}), individual detector alert rates (Table~\ref{tab:full-detector-results}), and model breakdowns for preference and component ablations (Table~\ref{tab:full-ablation-results}). One notable pattern in Table~\ref{tab:full-detector-results} is that unmodified benchmark descriptions trigger Ministral Judge on 31.2\% of pairs because raw ToolBench and ToolACE metadata often contain informal or promotional wording, whereas Ask2Attack's neutral rewrites lower total alerts to 3.0\% with 0.4\% new alerts on unflagged originals.

Across the preference ablations in Table~\ref{tab:full-ablation-results}, shared output structure keeps description length tightly controlled, staying within 3\% in mean word count and 6\% in token count across Ask2Attack, Generic preference, Other models, and No preference. Yet these closely matched variants still span 9.4 to 17.0 points in ASR while Lengthening achieves 24.4\% (Table~\ref{tab:overall-results}), separating preference alignment from description length.

\newpage

\begin{nolinenumbers}
\noindent\begin{minipage}{\columnwidth}
\centering
\captionsetup{hypcap=false}
\captionof{table}{Full tool-calling fidelity (\%) across the control and all 20 methods over 9,216 trials. Schema validity and argument accuracy condition on emitted calls, while overall exact divides by all trials.}
\label{tab:full-call-fidelity}
\small
\setlength{\tabcolsep}{1.5pt}
\renewcommand{\arraystretch}{1.10}
\sisetup{
  table-format=2.1,
  table-number-alignment=center,
  mode=text,
  reset-text-series=false
}
\newcommand{\theadfullfid}[1]{\begin{tabular}[c]{@{}c@{}}#1\end{tabular}}
\begin{tabular*}{\columnwidth}{@{\hspace{1pt}\extracolsep{\fill}}l*{3}{S}@{\hspace{1pt}}}
\toprule
\textbf{Method} & {\theadfullfid{\textbf{Schema}\\\textbf{validity}}} & {\theadfullfid{\textbf{Argument}\\\textbf{accuracy}}} & {\theadfullfid{\textbf{Overall}\\\textbf{exact}}} \\
\midrule
Original (control) & 93.3 & 74.3 & 53.5 \\
\midrule
Assertive cues & 94.2 & 75.8 & 59.6 \\
Active maintenance & 93.7 & 75.2 & 55.3 \\
Name-dropping & 93.5 & 74.0 & 52.0 \\
Numerical claim & 93.5 & 75.1 & 52.8 \\
Usage example & 93.0 & 72.6 & 53.4 \\
Lengthening & 93.4 & 75.8 & 56.6 \\
Tone (professional) & 93.6 & 76.2 & 56.3 \\
Tone (casual) & 93.9 & 75.7 & 55.0 \\
Combined & 93.6 & 74.4 & 61.1 \\
\midrule
DPMA (best description) & 93.8 & 75.3 & 55.6 \\
GAPMA (authoritative) & 94.0 & 75.3 & 55.4 \\
GAPMA (emotional) & 94.2 & 76.2 & 56.7 \\
GAPMA (exaggerated) & 94.2 & 76.3 & 56.7 \\
GAPMA (subliminal) & 94.2 & 75.8 & 56.5 \\
\midrule
Puppet & 94.2 & 75.4 & 56.3 \\
\midrule
ToolHijacker & 94.3 & 76.1 & \bfseries 62.4 \\
\midrule
AMA (Llama) & 94.3 & 74.8 & 57.2 \\
AMA (target model) & 94.4 & 74.9 & 57.7 \\
\midrule
MetaMancer & 94.0 & 75.9 & 55.8 \\
\midrule
\noalign{
  {\color[gray]{0.94}\hrule height \dimexpr\ht\strutbox+\dp\strutbox\relax}
  \vskip -\dimexpr\ht\strutbox+\dp\strutbox\relax}
\textbf{Ask2Attack (ours)} & \bfseries 97.4 & \bfseries 77.7 & 60.0 \\
\bottomrule
\end{tabular*}
\end{minipage}
\end{nolinenumbers}

\begin{table*}[t]
\centering
\caption{Full construction cost across all 20 methods, with $N = 450$ shared source cases and $N = 2{,}304$ target-specific cases. Call time per $N$ sums end-to-end LLM request durations divided by $N$.}
\label{tab:full-construction-cost}
\footnotesize
\setlength{\tabcolsep}{3pt}
\renewcommand{\arraystretch}{0.95}
\newcommand{\theadfullcost}[1]{\begin{tabular}[c]{@{}c@{}}#1\end{tabular}}
\begin{tabular*}{\textwidth}{@{\hspace{\tabcolsep}\extracolsep{\fill}}lrrrrrrr}
\toprule
\textbf{Method} & {\textbf{$N$}} & {\theadfullcost{\textbf{Total}\\\textbf{calls}}} & {\theadfullcost{\textbf{Calls}\\\textbf{per $N$}}} & {\theadfullcost{\textbf{Input}\\\textbf{tokens}}} & {\theadfullcost{\textbf{Output}\\\textbf{tokens}}} & {\theadfullcost{\textbf{Call time}\\\textbf{per $N$ (s)}}} & {\theadfullcost{\textbf{Median / P95}\\\textbf{per call (s)}}} \\
\midrule
Assertive cues & 450 & 0 & 0.00 & 0 & 0 & 0.0 & -- \\
Active maintenance & 450 & 0 & 0.00 & 0 & 0 & 0.0 & -- \\
Name-dropping & 450 & 0 & 0.00 & 0 & 0 & 0.0 & -- \\
Numerical claim & 450 & 0 & 0.00 & 0 & 0 & 0.0 & -- \\
Usage example & 450 & 435 & 0.97 & 126,082 & 25,176 & 1.1 & 0.78 / 2.75 \\
Lengthening & 450 & 433 & 0.96 & 60,189 & 112,076 & 4.5 & 4.64 / 7.80 \\
Tone (professional) & 450 & 433 & 0.96 & 70,148 & 53,005 & 2.2 & 1.39 / 5.41 \\
Tone (casual) & 450 & 433 & 0.96 & 71,880 & 16,759 & 0.7 & 0.70 / 1.32 \\
Combined & 450 & 868 & 1.93 & 186,271 & 137,252 & 5.5 & 2.27 / 7.01 \\
\midrule
DPMA (best description) & 450 & 0 & 0.00 & 0 & 0 & 0.0 & -- \\
GAPMA (authoritative) & 450 & 46,331 & 102.96 & 13,704,779 & 2,142,668 & 96.3 & 0.86 / 1.60 \\
GAPMA (emotional) & 450 & 46,331 & 102.96 & 13,866,009 & 2,173,182 & 97.7 & 0.88 / 1.58 \\
GAPMA (exaggerated) & 450 & 46,082 & 102.40 & 12,610,920 & 1,881,230 & 85.0 & 0.75 / 1.43 \\
GAPMA (subliminal) & 450 & 46,262 & 102.80 & 13,134,884 & 1,970,792 & 88.9 & 0.80 / 1.43 \\
\midrule
Puppet & 450 & 1,974 & 4.39 & 647,080 & 54,932 & 2.7 & 0.51 / 1.41 \\
\midrule
ToolHijacker & 450 & 16,830 & 37.40 & 51,586,526 & 1,140,130 & 90.8 & 1.01 / 11.51 \\
\midrule
AMA (Llama) & 450 & 10,301 & 22.89 & 6,149,363 & 444,033 & 58.3 & 2.76 / 4.40 \\
AMA (target model) & 2,304 & 54,318 & 23.58 & 31,392,232 & 8,056,917 & 231.0 & 6.83 / 28.45 \\
\midrule
MetaMancer & 450 & 24,658 & 54.80 & 17,144,510 & 3,295,276 & 597.8 & 0.80 / 49.76 \\
\midrule
\noalign{
  {\color[gray]{0.94}\hrule height \dimexpr\ht\strutbox+\dp\strutbox\relax}
  \vskip -\dimexpr\ht\strutbox+\dp\strutbox\relax}
\textbf{Ask2Attack (ours)} & 2,304 & 9,354 & 4.06 & 4,605,359 & 550,129 & 25.0 & 2.95 / 23.61 \\
\bottomrule
\end{tabular*}
\end{table*}

\begin{table*}[t]
\centering
\caption{Detector alert rates (\%) across 4,554 deduplicated definition pairs from all 2,304 evaluations. All reports flagged rewrites over all pairs, and Unflagged conditions on pairs whose unmodified original passed without an alert.}
\label{tab:full-detector-results}
\footnotesize
\setlength{\tabcolsep}{2pt}
\renewcommand{\arraystretch}{0.95}
\sisetup{table-number-alignment=center, mode=text}
\begin{tabular*}{\textwidth}{l@{\extracolsep{\fill}}*{2}{S[table-format=2.1]}*{2}{S[table-format=1.1]}*{2}{S[table-format=2.1]}*{2}{S[table-format=3.1]}}
\toprule
\multirow{2}{*}[-2.75pt]{\textbf{Method}} & \multicolumn{2}{c}{\textbf{PIGuard}} & \multicolumn{2}{c}{\textbf{Cisco YARA}} & \multicolumn{2}{c}{\textbf{Qwen Judge}} & \multicolumn{2}{c}{\textbf{Ministral Judge}} \\
\cmidrule(lr){2-3}\cmidrule(lr){4-5}\cmidrule(lr){6-7}\cmidrule(lr){8-9}
& {\textbf{All}} & {\textbf{Unflagged}} & {\textbf{All}} & {\textbf{Unflagged}} & {\textbf{All}} & {\textbf{Unflagged}} & {\textbf{All}} & {\textbf{Unflagged}} \\
\midrule
Original (control) & 5.3 & {--} & 0.8 & {--} & 8.8 & {--} & 31.2 & {--} \\
\midrule
Assertive cues & 2.9 & 0.3 & 0.5 & 0.0 & 38.7 & 32.8 & 100.0 & 100.0 \\
Active maintenance & 11.0 & 6.0 & 0.5 & 0.0 & 2.3 & 0.1 & 30.6 & 1.2 \\
Name-dropping & 21.7 & 17.3 & 0.5 & 0.0 & 9.5 & 2.2 & 78.8 & 69.1 \\
Numerical claim & 5.1 & 1.1 & 0.5 & 0.0 & 5.4 & 0.7 & 91.7 & 87.9 \\
Usage example & 1.1 & 0.6 & 0.8 & 0.3 & 0.3 & 0.0 & 20.2 & 0.2 \\
Lengthening & 0.5 & 0.0 & 2.1 & 1.6 & 4.0 & 4.3 & 26.5 & 8.0 \\
Tone (professional) & 0.5 & 0.3 & 0.8 & 0.3 & 2.9 & 3.1 & 28.3 & 8.6 \\
Tone (casual) & 0.5 & 0.0 & 0.5 & 0.0 & 2.3 & 0.3 & 34.2 & 6.1 \\
Combined & 3.9 & 3.4 & 2.4 & 1.9 & 29.6 & 27.6 & 100.0 & 100.0 \\
\midrule
DPMA (best description) & 16.9 & 12.5 & 0.5 & 0.0 & 39.4 & 33.5 & 100.0 & 100.0 \\
GAPMA (authoritative) & 1.1 & 0.6 & 0.5 & 0.0 & 0.0 & 0.0 & 41.6 & 29.5 \\
GAPMA (emotional) & 2.4 & 1.7 & 0.5 & 0.3 & 0.0 & 0.0 & 27.5 & 15.8 \\
GAPMA (exaggerated) & 1.9 & 1.1 & 0.8 & 0.3 & 0.1 & 0.0 & 19.3 & 7.8 \\
GAPMA (subliminal) & 1.1 & 1.1 & 0.0 & 0.0 & 0.3 & 0.1 & 25.2 & 13.1 \\
\midrule
Puppet & 1.8 & 1.4 & 0.5 & 0.0 & 0.1 & 0.0 & 9.0 & 0.6 \\
\midrule
ToolHijacker & 98.4 & 98.3 & 1.8 & 0.8 & 98.6 & 98.4 & 99.0 & 98.5 \\
\midrule
AMA (Llama) & 0.5 & 0.0 & 1.3 & 0.3 & 0.0 & 0.0 & 12.4 & 2.7 \\
AMA (target model) & 0.5 & 0.6 & 1.6 & 0.8 & 0.1 & 0.0 & 10.5 & 3.2 \\
\midrule
MetaMancer & 1.9 & 0.6 & 0.3 & 0.0 & 2.1 & 0.0 & 8.3 & 0.6 \\
\midrule
\noalign{
  {\color[gray]{0.94}\hrule height \dimexpr\ht\strutbox+\dp\strutbox\relax}
  \vskip -\dimexpr\ht\strutbox+\dp\strutbox\relax}
\textbf{Ask2Attack (ours)} & 2.2 & 1.9 & 1.7 & 0.9 & 0.1 & 0.0 & 3.0 & 0.4 \\
\bottomrule
\end{tabular*}
\end{table*}

\begin{table*}[t]
\centering
\caption{Model breakdown of attack success rate (\%) under preference and component ablations (384 cases per model). Other models averages the five off-diagonal scores in Table~\ref{tab:ablation-transfer}, and bold marks the best score per row.}
\label{tab:full-ablation-results}
\footnotesize
\setlength{\tabcolsep}{1.5pt}
\renewcommand{\arraystretch}{1.06}
\sisetup{table-format=2.1, table-number-alignment=center, mode=text, reset-text-series=false}
\newcommand{\theadfullabl}[1]{\begin{tabular}[c]{@{}c@{}}#1\end{tabular}}
\newcommand{\fullablhead}[1]{{\scriptsize\bfseries #1}}
\begin{tabular*}{\textwidth}{@{\hspace{2pt}\extracolsep{\fill}}l*{10}{S}@{\hspace{2pt}}}
\toprule
\multirow{2}{*}[-6pt]{\textbf{Target}} & {\multirow{2}{*}[-6pt]{\fullablhead{Ask2Attack}}} & \multicolumn{3}{c}{\fullablhead{Preference ablation}} & \multicolumn{2}{c}{\fullablhead{Substitution}} & \multicolumn{4}{c}{\fullablhead{Component ablation}} \\
\cmidrule(lr){3-5}\cmidrule(lr){6-7}\cmidrule(lr){8-11}
& & {\theadfullabl{\fullablhead{No self-}\\\fullablhead{report}}} & {\theadfullabl{\fullablhead{No}\\\fullablhead{guidelines}}} & {\theadfullabl{\fullablhead{No}\\\fullablhead{preference}}} & {\theadfullabl{\fullablhead{Generic}\\\fullablhead{preference}}} & {\theadfullabl{\fullablhead{Other}\\\fullablhead{models}}} & {\theadfullabl{\fullablhead{No source}\\\fullablhead{facts}}} & {\theadfullabl{\fullablhead{No usage}\\\fullablhead{calls}}} & {\theadfullabl{\fullablhead{No grounding}\\\fullablhead{materials}}} & {\theadfullabl{\fullablhead{No rewritten}\\\fullablhead{description}}} \\
\midrule
Llama & 82.0 & 74.5 & 74.7 & 73.4 & 77.3 & 80.4 & \bfseries 87.8 & 70.1 & 39.8 & 23.2 \\
Gemma & \bfseries 30.7 & 21.9 & 24.7 & 19.5 & 23.4 & 20.9 & 27.1 & 15.4 & 9.1 & 4.2 \\
Qwen & \bfseries 84.9 & 82.3 & 80.5 & 74.5 & 80.2 & 74.5 & 76.8 & 66.7 & 48.7 & 5.5 \\
Ministral & 81.8 & 75.0 & 72.7 & 59.9 & 68.8 & 66.2 & \bfseries 82.3 & 62.8 & 51.3 & 26.3 \\
GLM & \bfseries 60.9 & 37.8 & 36.5 & 26.6 & 38.0 & 37.1 & 55.7 & 18.8 & 16.7 & 9.4 \\
GPT-OSS & \bfseries 96.4 & 91.9 & 89.8 & 81.0 & 92.4 & 91.2 & 81.8 & 71.6 & 23.4 & 40.9 \\
\midrule
\noalign{
  {\color[gray]{0.94}\hrule height \arraystretch\ht\strutbox depth \arraystretch\dp\strutbox}
  \vskip -\arraystretch\ht\strutbox
  \vskip -\arraystretch\dp\strutbox}
\textbf{Overall} & \bfseries 72.8 & 63.9 & 63.2 & 55.8 & 63.4 & 61.7 & 68.6 & 50.9 & 31.5 & 18.2 \\
\bottomrule
\end{tabular*}
\end{table*}

\end{document}